\documentclass[letterpaper,journal]{IEEEtran}

\usepackage[accsupp]{axessibility}
\usepackage{mathtools}
\usepackage{amssymb}
\usepackage{enumitem}
\usepackage{amsfonts}
\usepackage{pifont}
\usepackage{amsopn}
\usepackage{graphicx}
\usepackage{textcomp}
\usepackage{xfrac}
\usepackage{ifthen}
\usepackage{xspace}
\usepackage{caption}
\usepackage{wrapfig}
\usepackage[ruled,vlined,linesnumbered]{algorithm2e}
\usepackage{overpic}
\usepackage{colortbl}  %
\usepackage{multirow}
\SetAlFnt{\small}
\SetAlCapFnt{\small}
\SetAlCapNameFnt{\small}
\usepackage{booktabs}
\usepackage{footnote}

\usepackage[thicklines]{cancel}
\usepackage[table]{xcolor}

\definecolor{green}{rgb}{0, 0.4, 0}
\definecolor{orange}{rgb}{0.8, 0.6, 0.2}
\definecolor{red}{rgb}{1.0, 0.0, 0.0}
\definecolor{teal}{rgb}{0.0, 0.4, 0.4}
\definecolor{purple}{rgb}{0.65,0,0.65}
\definecolor{saffron}{rgb}{0.95,0.75,0.2}
\definecolor{turquoise}{rgb}{0.0,0.5,0.5}
\definecolor{brown}{rgb}{0.5, 0.16, 0.16}
\definecolor{linkcolor}{RGB}{76, 148, 216}
\newcommand{\new}[1]{{\color{black}#1}}
\newcommand{\minor}[1]{{\color{black}#1}}
\newcommand{\renew}[1]{{\color{black}#1}}

\definecolor{mygreen}{RGB}{4,176,81} %
\definecolor{myred}{RGB}{227,100,75} %
\definecolor{myblue}{RGB}{61,97,216} %

\newcommand{\cI}{\mathcal{I}}
\newcommand{\cC}{\mathcal{C}}
\newcommand{\cS}{\mathcal{S}}
\newcommand{\cM}{\mathcal{M}}
\newcommand{\cN}{\mathcal{N}}
\newcommand{\cE}{\mathcal{E}}
\newcommand{\cA}{\mathcal{A}}
\newcommand{\cL}{\mathcal{L}}

\newcommand{\cP}{\mathcal{P}}

\newcommand{\name}{CogNav}
\newcommand{\newname}{Fast-CogNav}
\newcommand{\detname}{BoxDet}
\def\BibTeX{{\rm B\kern-.05em{\sc i\kern-.025em b}\kern-.08em
    T\kern-.1667em\lower.7ex\hbox{E}\kern-.125emX}}
\usepackage{balance}
\begin{document}
\title{Fast-CogNav: Efficient Cognitive Process Modeling for Object Goal Navigation with LLMs}
\author{
Yihan Cao$^{1}$
Jiazhao Zhang$^{2}$
Zhinan Yu$^{1}$
Wengang Fan$^{1}$
Renjiao Yi$^{1}$
Chenyang Zhu$^{1, \dagger}$
Kai Xu$^{3, 4, \dagger}$ \\
\small{$^1$College of Computer Science and Technology, National University of Defense Technology}
\\
\small{$^2$ CFCS, School of Computer Science, Peking University }
\\
\small{$^3$ Institute of AI for
Industries, Chinese Academy of Sciences  \quad $^4$ Jiangsu Key Laboratory of AI for Industries}

}
\maketitle

\begin{abstract}
Object goal navigation (ObjectNav) is a fundamental task in embodied AI, requiring an agent to locate a target object in previously unseen environments. This task is particularly challenging because it requires both perceptual and cognitive processes, including object recognition and decision-making. While substantial advancements in perception have been driven by the rapid development of visual foundation models, progress on the cognitive aspect remains constrained, primarily limited to either implicit learning through simulator rollouts or explicit reliance on predefined heuristic rules.
\new{Furthermore, in addition to navigational accuracy, efficiency is of paramount importance in real-world scenarios. The prevailing emphasis on success rates in existing algorithms often comes at the expense of real-time performance, leaving computational latency unaddressed.}
Inspired by neuroscientific findings demonstrating that humans maintain and dynamically update fine-grained cognitive states during object search tasks in novel environments,
\renew{we present Fast-CogNav, an efficiency-oriented extension of CogNav that retains its five-state cognitive formulation while improving perception, graph construction, and planning. First, BoxDet combines the geometric box generation and multi-view fusion pipeline of BoxFusion with Set-of-Box prompting and asynchronous local vision-language recognition. Second, residual cognitive planning organizes decision context around scene changes and recent navigation history, while confidence-driven landmark selection avoids additional LLM queries for unambiguous decisions. Third, geometry-grounded relation reasoning reuses fused object semantics and 3D geometry to reduce repeated visual inference, and reduced-frequency scene-graph updating further lowers processing cost. Fast-CogNav achieves $77.3\%$ SR and $38.9\%$ SPL on HM3D, with competitive results on MP3D and RoboTHOR. Under our evaluation setup, it reduces the average processing time from 3.03 s to 0.81 s per navigation step relative to CogNav, corresponding to a 3.74× speedup. Experiments on two physical robots further demonstrate its practical applicability.}

\end{abstract}
\vspace{-6pt}


\section{Introduction}
\label{sec:intro}

Navigating an unseen environment to find a target object, known as object goal navigation (ObjectNav)~\cite{habitatchallenge2023, li2022object}, is a fundamental task for embodied agents and has received increasing attention in the computer vision and robotics fields in recent years. To achieve ObjectNav, an agent must efficiently explore the environment, effectively reason about the spatial arrangement of target objects, strategically plan an optimal path to the goal, and accurately identify the target object upon approaching it. Consequently, ObjectNav is widely recognized as a challenging task that integrates both perceptual and cognitive processes~\cite{sun2024survey,chaplot2020object}.

\begin{figure}[t]
\begin{center}
  \includegraphics[width=1 \linewidth]{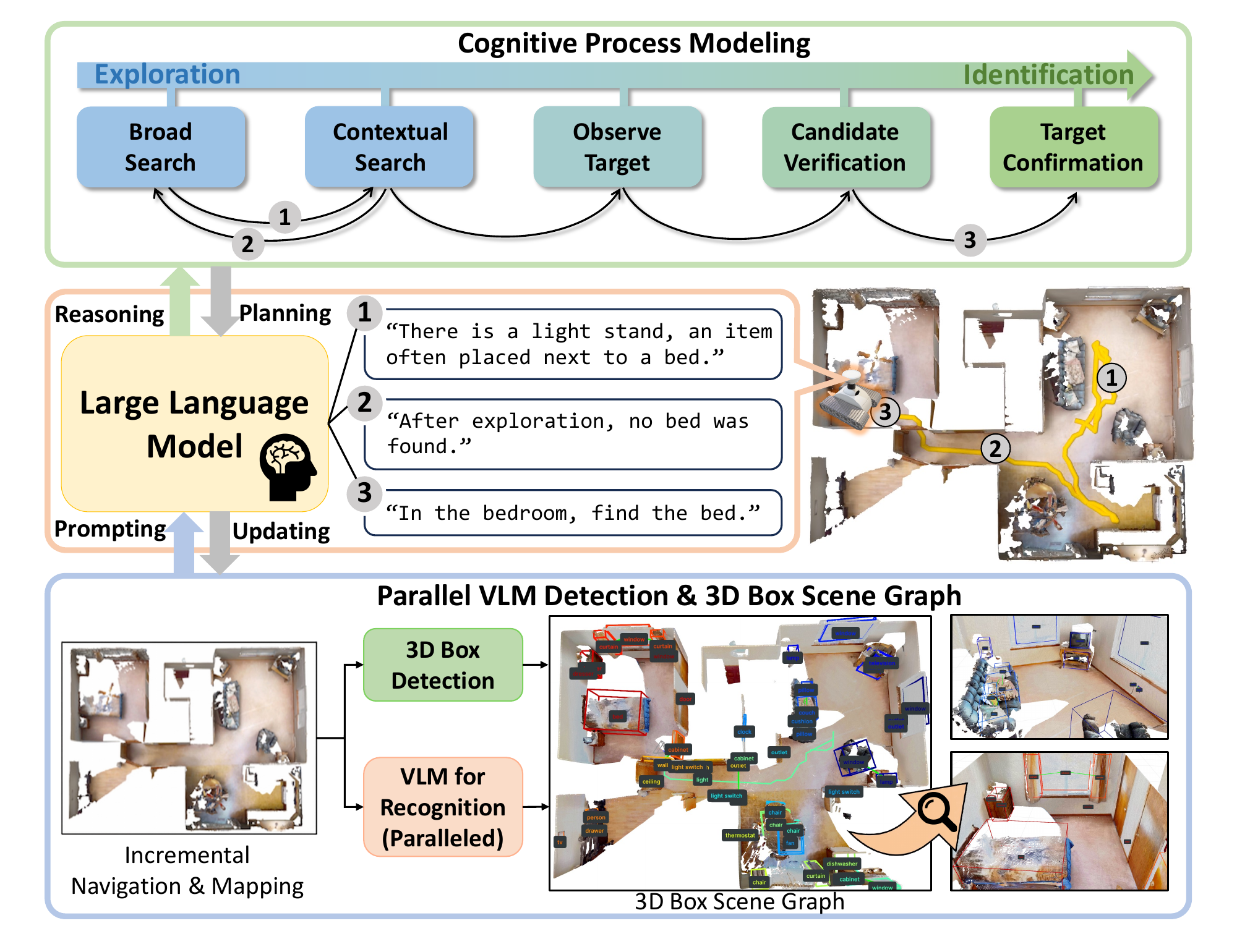}
\end{center}\vspace{-12pt}
   \caption{\new{We propose to model the cognitive process of object goal navigation with an LLM. The LLM is leveraged to reason the transitions of a spectrum of states ranging from exploration to identification via being prompted by a heterogeneous cognitive map. The cognitive map is constructed online and dynamically updated through, again, prompting the LLM.}}
\label{fig:teaser}
\vspace{-22pt}
\end{figure}

Recent advances in visual foundation models have significantly boosted the visual perception capabilities of embodied agents for scene understanding~\cite{radford2021learning, liu2024grounding}, enabling rapid progress in zero-shot ObjectNav. In contrast, modeling the cognitive process of ObjectNav has so far received limited progress. One methodology~\cite{chaplot2020object,dang2023search} involves implicit learning from demonstrations or rollouts generated by simulators~\cite{habitatchallenge2023,szot2021habitat,robothor}. However, due to the limited diversity of scenes and objects, these methods are known to suffer from poor generality in zero-shot settings.

Another approach~\cite{ramakrishnan2022poni,staroverov2022hierarchical,chen2024mapgpt} to modeling the cognitive process adopts pre-defined ObjectNav states and heuristic rules of state transition with prescribed thresholds~\cite{chaplot2020object}. These explicit methods typically use two states, \textit{i.e.}, exploration and identification, demonstrating promising generality in handling diverse environments across various benchmarks. Moreover, explicitly decoupling the perceptual and cognitive processes leads to a hierarchical solution that naturally fits into zero-shot settings.
However, the coarse two-state modeling fails to capture the full-fledged cognitive process of ObjectNav, such as utilizing scene context or making additional observations to verify the target object.
\new{Additionally, current identification models leverage 2D foundation models~\cite{zhang2023simple,liu2024grounding} for instance segmentation and prioritize 3D fusion to bolster identification~\cite{gu2024conceptgraphs,tang2025onlineanyseg}, we observe two critical limitations:  foundation models often exhibit diminished precision on small-scale objects, and performing inference solely on cropped image patches leads to a loss of global spatial context. Furthermore, the prohibitive computational overhead of 3D reconstruction and fusion hinders real-time deployment in practical robotic navigation.}

Neuroscientific evidence suggests that human brains maintain fine-grained cognitive states and continuously updates the states during object searches by, for instance, utilizing the context or making additional observations to verify~\cite{crivelli2023goal}. Inspired by this, two key questions are involved in modeling human cognitive process: \textit{How to set up a reasonable set of cognitive states and how to learn the state transitions to achieve efficient ObjectNav?} The latter requires extensive demonstrations to learn and is often difficult to attain cross-target or cross-scene generalization, especially when working on fine-grained states.

\renew{Our previous work, CogNav~\cite{cao2025cognav}, models ObjectNav using five cognitive states and LLM-based state transitions grounded in an online heterogeneous cognitive map. This formulation supports context-aware exploration and target verification, but repeated perception, map construction, and reasoning introduce substantial runtime overhead. Building on this formulation, Fast-CogNav improves the efficiency of the perception and planning pipeline while retaining the cognitive states and their navigation roles. The extension addresses both high-frequency visual processing and redundant reasoning over accumulated scene information.
}

To maintain the incremental observations of the environment during navigation, we retain the heterogeneous cognitive map of CogNav and improve its construction and use during navigation that encompasses: 1) a scene graph whose nodes represent detected objects with semantic descriptions and edges encode spatial relationships; 2) a navigation landmark graph, which records locations of interest in finding the target object; and 3) a top-view occupancy map for path planning. The heterogeneous cognitive map is incrementally constructed and can be dynamically updated or corrected through, again, prompting an LLM to ensure the map quality.

\new{To address the aforementioned challenges, we propose a novel detection framework~\detname\  inspired by BoxFusion~\cite{lan2025boxfusion}. Instead of performing computationally expensive point-cloud reconstruction, we construct a lightweight 3D bounding-box-based scene graph. This approach abstracts instances into 3D bounding boxes to mitigate computational overhead while enhancing small-object detection. Furthermore, we integrate a parallelized local VLM that identifies these instances—serving as graph nodes—by processing prompts derived from detection results.}

\renew{Beyond perception, Fast-CogNav reduces redundant computation in graph construction and global planning. Geometry-grounded relation reasoning reuses fused object labels and 3D box geometry instead of repeatedly querying a VLM for visual relations. Residual cognitive planning separates persistent decision context from scene changes and retains recent navigation history to support coherent exploration. Confidence-driven landmark selection directly resolves decisions supported by sufficiently strong evidence and invokes the LLM when landmark selection remains ambiguous. Together with asynchronous semantic recognition and reduced-frequency scene-graph updates, these components improve the accuracy–efficiency trade-off of the navigation process.
}

Our \newname, with LLM-driven cognitive process modeling, leads to highly efficient and even human-like navigation behaviors without needing fine-tuning of the LLM.
\renew{Fast-CogNav achieves SR scores of $77.3\%$ on HM3D, $49.2\%$ on MP3D, and $60.4\%$ on RoboTHOR. These results demonstrate competitive navigation performance across the evaluated benchmarks. Relative to CogNav, our final configuration reduces the average processing time from 3.03 s to 0.81 s per navigation step under our evaluation setup. Controlled model comparisons and component ablations further examine the contributions of model allocation, planning mechanisms, and execution scheduling to this improvement.}

To showcase the practical effectiveness of \newname, \emph{we have implemented it with two real robot settings, a custom-built mobile robot and a Unitree quadruped}, demonstrating encouraging results in real-world tests; see the accompanying video submitted in the supplementary.

The promising results indicate that our method achieves arguably a full exploitation of the cognitive potential of LLMs in realizing spatial intelligence, saving the effort of training a policy model with numerous samples or trials and limited generality.
Our contributions include:
\begin{itemize}
    \item \renew{An efficient zero-shot ObjectNav framework that models navigation through fine-grained cognitive states and uses LLM reasoning to guide state transitions and state-dependent navigation strategies.}
    \item \renew{An online heterogeneous cognitive map that integrates object-level semantic relationships, navigation landmarks, and occupancy information, grounding cognitive reasoning and navigation decisions in the observed environment.}
    \item \renew{An efficient perception and planning pipeline that combines box-based scene representation, asynchronous semantic recognition, and adaptive cognitive planning to reduce redundant computation while maintaining effective exploration and target identification.
    }
\end{itemize}

\renew{A previous version of this work was published at ICCV2025~\cite{cao2025cognav}. This journal extension retains the cognitive-state formulation and hierarchical navigation structure of CogNav while introducing substantial improvements to perception, graph construction, and planning. First, we introduce BoxDet, which builds on the geometric box generation and multi-view fusion pipeline of BoxFusion and incorporates Set-of-Box prompting with asynchronous local VLM recognition, replacing the dense voxel-based perception pipeline of CogNav. Second, we develop residual cognitive planning and confidence-driven landmark selection to reason over scene changes and recent navigation history while avoiding unnecessary landmark-selection queries. Third, geometry-grounded relation reasoning reuses fused object semantics and 3D geometry to avoid repeated visual inference, while reduced-frequency scene-graph updating further lowers computational overhead. We additionally expand the evaluation with recent navigation baselines, standalone 3D perception comparisons, controlled model configurations, component ablations, and navigation-time measurements in simulation and the real world. Together, these extensions reduce the average processing time from 3.03 s to 0.81 s per navigation step while improving navigation performance over CogNav.}

\section{Related works}

\begin{figure*}[t]
\begin{center}
  \includegraphics[width=1 \linewidth]{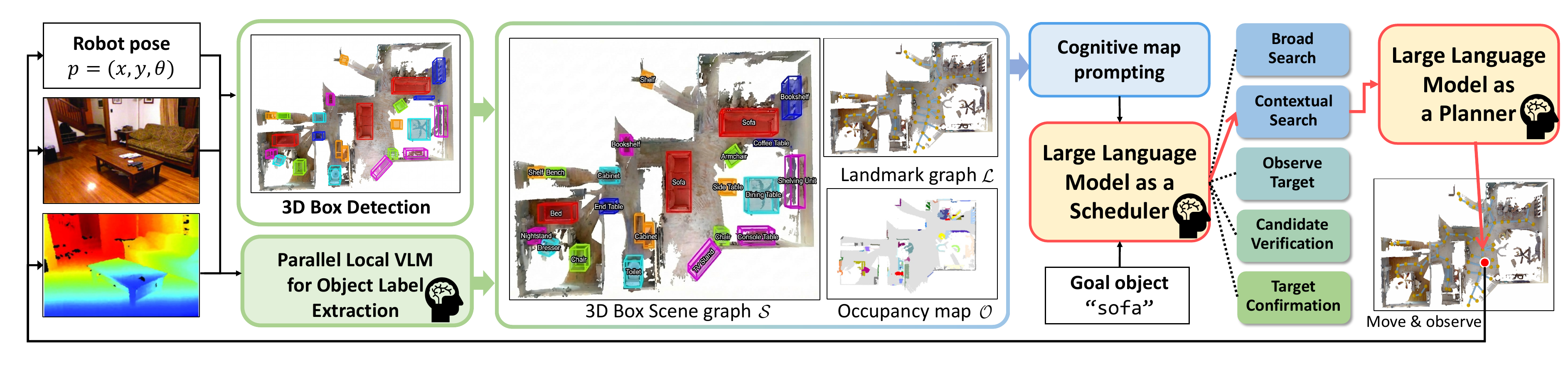}
\end{center}\vspace{-12pt}
   \caption{\renew{\textbf{Pipeline of \newname}: Our method takes a posed RGB-D sequence as input and incrementally constructs an online cognitive map, comprising a scene graph, a landmark graph, and an occupancy map. Specifically, we employ BoxDet to extract 3D instance boxes, followed by a parallel local VLM module to efficiently assign semantic labels to these boxes for scene graph construction. We then perform cognitive map prompting by encoding cognitive information and goal object into a text prompt used to query the LLM to determine the next cognitive state. Based on the state, the LLM is queried again to select a landmark to guide the robot. A deterministic local planner is used to generate a path to the selected landmark.}}
\label{fig:pipeline}
\vspace{-16pt}
\end{figure*}

\textbf{Object Goal Navigation.}
Object goal navigation (ObjectNav) is a fundamental task for embodied agents. Existing ObjectNav approaches fall largely into two categories: end-to-end learning and modular methods \cite{chaplot2020object,ramakrishnan2022poni,zhou2023esc,yu2023l3mvn}. End-to-end methods learn to map observations to actions directly with reinforcement learning (RL) \cite{dang2023search} or imitation learning (IL) \cite{ramrakhya2023pirlnav}. However, they face challenges in sim-to-real transfer and computational efficiency. Modular methods, as proposed in \cite{chaplot2020object}, decompose navigation into three key components: a mapping module for online environment representation \cite{zhang20233d,staroverov2022hierarchical}, a policy module for long-term goal selection \cite{chaplot2020object,ramakrishnan2022poni,zhang20233d}, and a path planning module for action planning~\cite{sethian1996fast}. With the advancements in multi-modal representation learning \cite{radford2021learning}, ObjectNav now enables open-vocabulary object localization.

Unlike conventional object navigation, zero-shot object navigation focuses on locating objects of unseen categories while enhancing exploration efficiency. Recent studies \cite{yu2023l3mvn,zhou2023esc} integrate common sense knowledge from large language models (LLMs) to enable zero-shot decision making. Approaches such as OPENFMNAV \cite{kuang2024openfmnav} and TriHelper \cite{zhang2024trihelper} leverage LLMs to reason about scene information and select the next goal from a set of candidates. SG-NAV \cite{yin2024sg} utilizes LLMs to infer navigation points by analyzing structural relationships in scene graphs near frontier regions.
\renew{Recent work also addresses the efficiency of zero-shot navigation. ApexNav~\cite{zhang2025apexnav} combines adaptive exploration with target-centric semantic fusion, while EfficientNav~\cite{yang2026efficientnav} reduces planning overhead through semantic memory retrieval and KV-cache reuse. Fast-CogNav focuses on complementary sources of overhead in a cognitive navigation pipeline: visual recognition, scene-graph maintenance, prompt construction, and landmark selection. Its residual prompts describe scene changes together with persistent decision context, and its confidence-driven selection reduces additional reasoning queries when the available evidence already supports a navigation decision.
}

\noindent\textbf{Vision-Language Models for ObjectNav.}
Vision-Language Models (VLMs) \cite{brown2020language,achiam2023gpt} have become pivotal in zero-shot navigation due to their strong reasoning and generalization capabilities. Recent studies \cite{yu2023l3mvn,kuang2024openfmnav,chen2024mapgpt,zhou2024navgpt} utilize VLMs to infer semantic relationships between objects and rooms, facilitating the optimal selection of navigation points from frontiers. Long et al.~\cite{long2024instructnav} propose a Dynamic Chain-of-Navigation framework to guide LLMs in handling diverse navigation instructions, while \cite{yin2024sg} employs a hierarchical Chain-of-Thought mechanism for scene graph reasoning, improving decision-making accuracy.

Since VLMs require text-based prompts for comprehension and analysis, constructing effective, LLM-friendly scene representations is crucial to extract relevant information from observations and convert them into LLM-readable descriptions. Most modular methods \cite{yu2023l3mvn,kuang2024openfmnav} adopt an explicit top-down semantic grid map \cite{chaplot2020object}, where frontiers are extracted to guide navigation. Zhang et al.~\cite{zhang20233d} enhance this approach by integrating 3D point-based scene representations as input. VoroNav \cite{wu2024voronav} introduces the Reduced Voronoi Graph to extract exploratory paths and planning nodes for efficient navigation. InstructNav \cite{long2024instructnav} leverages multi-sourced value maps to model key navigation elements.
Meanwhile, the works of \cite{werby2024hierarchical,yin2024sg} utilize scene graphs as richer scene representations.
Building on the information richness of scene graphs and the improved reachable point representation of \cite{wu2024voronav}, we propose a heterogeneous map, a structured scene representation, to enhance VLM-driven scene understanding and navigation reasoning.

\noindent\textbf{Scene representation for ObjectNav.}
\new{Navigation methods generally follow either an end-to-end or a modular paradigm. End-to-end RL/VLA models map visual observations directly to actions~\cite{zhang2024navid}, whereas modular methods use scene representations to support exploration and planning~\cite{kuang2024openfmnav,yin2024sg}.}

\new{Navigation systems use either explicit scene representations, such as point clouds, voxels, and occupancy maps, or implicit representations, such as NeRF and Gaussian Splatting~\cite{mildenhall2021nerf,kerbl3Dgaussians}. Beyond geometric reconstruction, navigation requires representations that support incremental updates and provide compact spatial-semantic cues to LLMs/VLMs. Existing methods therefore organize visual observations using structured representation~\cite{li2017grass}, like scene graphs~\cite{gu2024conceptgraphs} or hierarchical maps~\cite{long2024instructnav} for reasoning and planning.}

\new{Dense 3D reconstruction remains time- and memory-intensive, although navigation primarily requires object semantics and spatial locations. Cubify Anything~\cite{lazarow2025cubify} and BoxFusion~\cite{lan2025boxfusion} demonstrate that 3D boxes enable efficient localization and multi-view geometric refinement. However, BoxFusion recognizes cropped objects using CLIP, discarding global context and causing ambiguity for small instances.}
\section{Method}

\textbf{Task definition.}
The object goal navigation task requires the agent to navigate within an unknown environment to find an object in a given category $c$. At each time step $t$, the agent receives a posed RGB-D image $ I_t = \left \langle I_t^{\text{rgb}},I_t^{\text{depth}}, p_t \right \rangle$ where pose $p_t$ includes both location and orientation $p_t = (x_t, y_t, \theta_t)$.
The policy then predicts and executes an action $a_t \in \cA$, where $\cA$ consists of six actions: \texttt{move\_forward}, \texttt{turn\_left}, \texttt{turn\_right}, \texttt{look\_up}, \texttt{look\_down}, and \texttt{stop}. Given a limited time budget of 500 steps, the task succeeds if the agent stops within 1 meter of an object of $o$. By leveraging a foundation model \cite{radford2021learning,brown2020language,achiam2023gpt}, our method enables finding the target object in an open-vocabulary and zero-shot manner: the target category $c$ can be freely specified with text and the navigation system does not require any training or fine-tuning.

\noindent\textbf{Overview.}
\renew{Figure~\ref{fig:pipeline} summarizes \newname.
Given a target category $c$ and posed RGB-D observations $I_t$, BoxDet detects and fuses 3D instance boxes and performs semantic recognition in an asynchronous local VLM stream (Sec.~\ref{sec:fast_detection}). The resulting object representation supports the construction of a \emph{heterogeneous cognitive map} $\cC$ containing a scene graph $\cS$, a landmark graph $\cL$, and an occupancy map $\cM$ (Sec.~\ref{sec:cog_map}). At planning events, residual cognitive prompting combines persistent decision context, scene changes, and recent navigation history (Sec.~\ref{sec:cog_pro}). GPT-4V determines the cognitive state, after which the corresponding navigation strategy selects a landmark. For broad and contextual search, confidence-driven selection directly resolves sufficiently clear decisions and queries the LLM otherwise (Sec.~\ref{sec:cog_model}). The selected landmark is passed to the local planner for action generation.}

\begin{figure}[t]
\begin{center}
  \includegraphics[width=\linewidth]{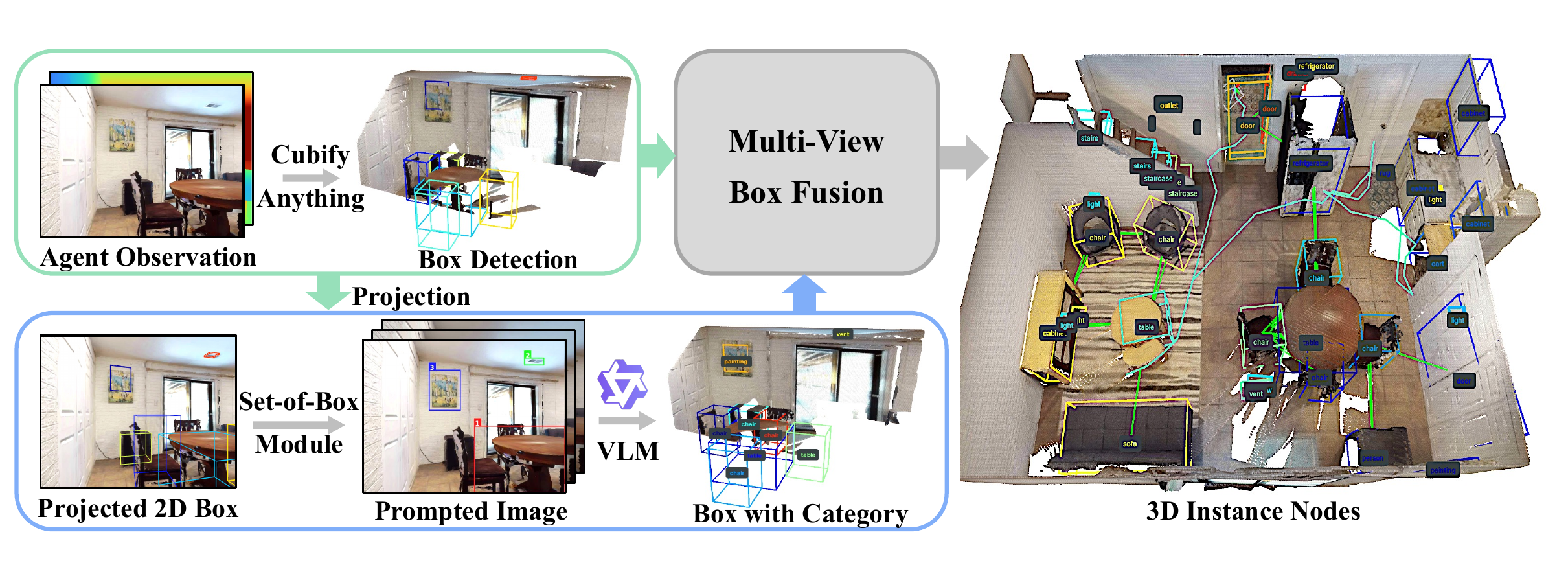}
\end{center}
\vspace{-10pt}
   \caption{\new{\textbf{Overview of the perception and detection pipeline. Our framework extracts 3D boxes via CubifyAnything~\cite{lazarow2025cubify}, identifies semantic categories using a Set-of-Box prompted local-VLM, and incrementally refines the global cognitive map through multi-view fusion.}}
   }
\label{fig:instance}
\vspace{-22pt}
\end{figure}

\subsection{\textbf{Fast Instance Detection}}
\label{sec:fast_detection}
\renew{BoxDet retains the geometric box generation and multi-view fusion pipeline of BoxFusion~\cite{lan2025boxfusion}, which uses Cubify Anything~\cite{lazarow2025cubify} to obtain 3D object proposals. Its main modification is semantic recognition: instead of applying CLIP to cropped object images, we project instance boxes onto the original image via $\mathbf{p}_t$ and use Set-of-Box prompts (Fig.~\ref{fig:instance}) to associate visual context with instance identifiers. A locally deployed Qwen3-VL-8B model predicts semantic labels, which are integrated across observations to support scene-graph construction and navigation.}

\noindent\textbf{Set-of-Box recognition module.}
\new{Given an observation $I_t$, we use Cubify Anything to extract 3D instance nodes $\cN_t$ and project their boxes onto the image plane. Crop-based CLIP recognition~\cite{lan2025boxfusion} discards global context, hindering small-object recognition, while directly supplying projected boxes to VLMs can cause category--box mismatches. Inspired by SoM~\cite{yang2023setofmark}, our Set-of-Box module marks boxes with instance identifiers, enabling context-aware semantic recognition within the original image.}

\new{Directly feeding all projected 2D boxes with marks into the VLM often yields inaccurate results due to mutual overlaps and occlusions among instances, as illustrated in Fig.~\ref{fig:instance} projected 2D boxes. To mitigate this, for the set of all projected 2D boxes derived from detected 3D instances node $\cN_t$ at timestep $t$, we formulate a constraint-satisfaction problem and resolve it using a graph coloring algorithm. Specifically, the algorithm ensures that overlapping 2D boxes are assigned to different prompted images, thereby minimizing the total number of input images while maintaining visual clarity, as demonstrated in Fig.~\ref{fig:instance} prompted images. These optimized set-of-box images are then processed by a locally-deployed 8B VLM. }
\renew{Asynchronous semantic recognition. Semantic recognition is submitted to a separate execution stream after box detection and visual prompting. The main navigation loop continues occupancy mapping and local navigation using the latest available semantic map while recognition is pending. Each recognition request preserves the correspondence between its source observation and instance identifiers, allowing returned labels to be associated with the appropriate fused objects. Completed predictions are incorporated through semantic fusion before updating scene-graph relations. This design allows recognition to overlap with other processing, although newly observed semantic information becomes available only after the corresponding request completes.
}

\noindent\textbf{Incremental instance box reconstruction.}
\new{To maintain a persistent and accurate environment representation, we dynamically manage a global repository of 3D instance nodes $\cN_t$. Each node encapsulates the spatial geometry and predicted semantic category of a detected instance, serving as the foundational layer for our cognitive map. Given that raw, per-frame detections are often susceptible to occlusions, misidentifications, and missing observations, we implement an incremental refinement pipeline to ensure temporal consistency. Specifically, our framework leverages a multi-view geometric fusion module~\cite{lan2025boxfusion} to stabilize the spatial parameters of each node $n \in \cN_t$ by aggregating geometric evidence across consecutive observations. Simultaneously, to bolster semantic robustness, we integrate multi-view category predictions through a dynamic voting mechanism. This process determines a consensus semantic label for each node, effectively mitigating single-frame artifacts and ensuring that the cognitive map remains reliable over long-term exploration. Finally, these refined instance nodes provide the necessary spatial-semantic priors to construct the set of edges $\cE_t$, forming a structured scene graph.}

\subsection{\textbf{Cognitive Map Construction}}
\label{sec:cog_map}

To comprehensively encode the scene environments, we online build a heterogeneous cognitive map $\cC$, which encompasses a scene graph $\cS$, a 2D occupancy map $\cM_t$, and a landmark graph $\cL_t$:
\begin{equation}
    \cC_t = \{\cS_t, \cM_t, \cL_t\}.
\end{equation}
The scene graph provides detailed semantic information about instances, while the 2D occupancy map provides spatial information about the layout of the scenes. More importantly, the landmark graph serves as an anchor to aggregate both semantic and spatial information and offers navigable candidates for the robot to navigate.Details are elaborated as follows:

\begin{figure}[t]
\begin{center}
  \includegraphics[width=0.95 \linewidth]{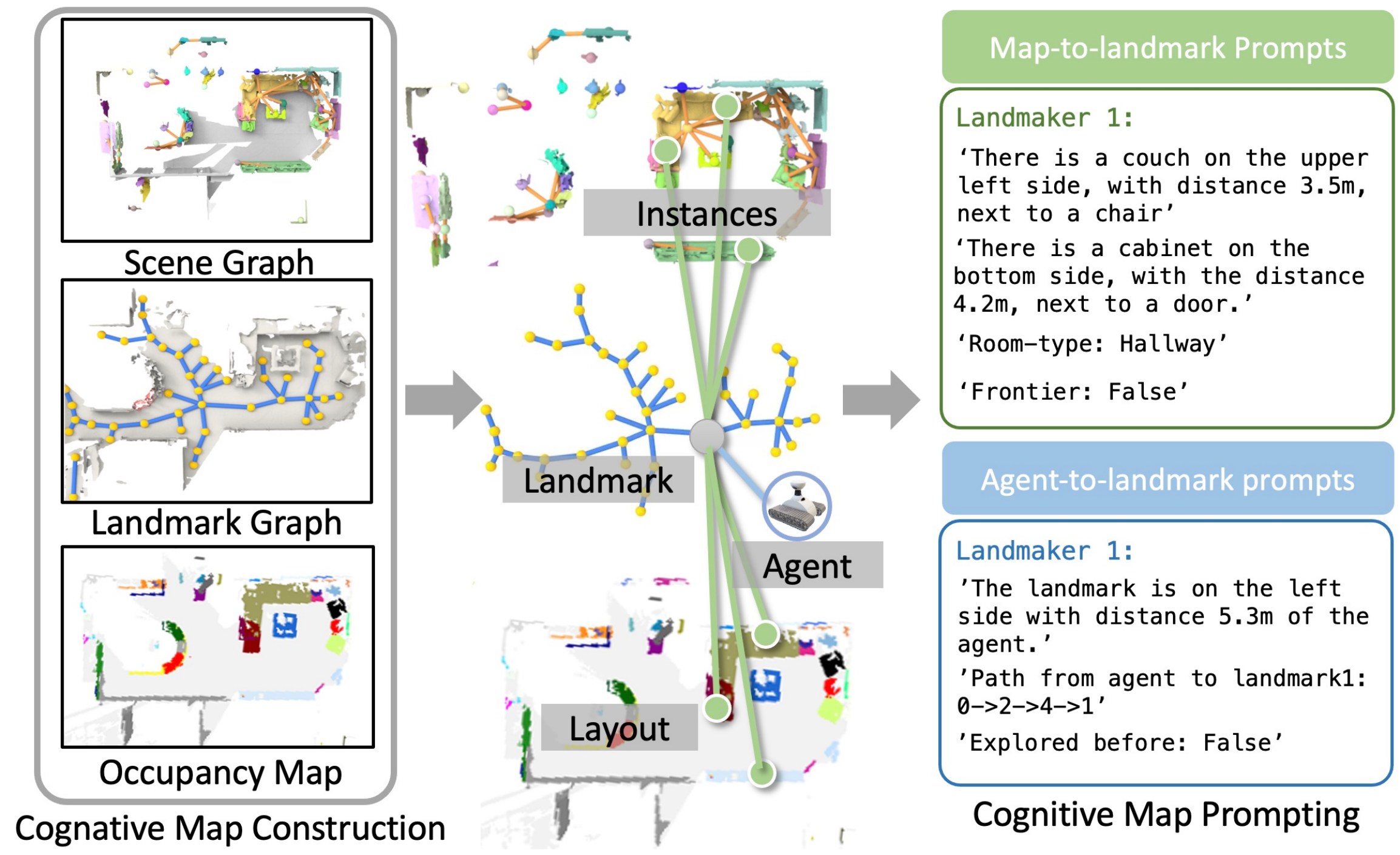}\vspace{-2pt}
\end{center}
   \caption{\textbf{Cognitive Map Prompting:} We encode knowledge from the cognitive map by constructing landmark-centered prompts encompassing both scene and agent information.}
\label{fig:cogmap}
\vspace{-14pt}
\end{figure}

\noindent\textbf{Scene graph.} The scene graph $\cS_t=\left \langle \cN_t,\cE_t \right \rangle $ is composed of the instance nodes $\cN_t$ and spital informative edges $\cE_t$. Here each node $n_t \in \cN_t$ is an instance in the environment along with its detailed description of its semantics and spatial context and each edge $e_t \in \cE_t$ indicates a spatial relationship between two nodes in $\cN_t$ from a candidate set \{ 'next to', 'on top of', 'inside of', 'under', 'hang on'\}.

\renew{\noindent\textbf{Geometry-grounded relation reasoning.}  BoxDet has already recognized object categories and consolidated them across observations. We therefore reuse these semantic labels together with 3D box dimensions, relative positions, and inter-object distances to construct scene-graph relations. For each candidate object pair, these structured attributes are provided to a text-based LLM query, which selects a relation from a predefined relation set. This separates visual recognition from semantic-spatial relation reasoning and avoids repeated VLM inference on image observations during relation construction. Both object recognition and relation reasoning are executed in an asynchronous processing stream that runs in parallel with the main navigation loop, with relation reasoning using the fused semantic labels once they become available. The main loop continues occupancy mapping and local navigation using the latest available cognitive map without waiting for either inference stage; completed relation predictions are subsequently incorporated into the scene graph.
}

\noindent\textbf{Occupancy map.} To provide spatial scene information, such as explored areas, unexplored areas, and frontiers, we construct a top-down occupancy map $\cM_t \in \mathbb{R}^{M \times M \times 4}$ from $I_t$, following the approach in~\cite{chaplot2020object}. $M \times M$ defines the map size with a grid resolution of $5 \text{cm}$. The first three channels indicate occupied areas, explored regions, and the agent location, respectively. The fourth channel incorporates the projected 3D instance nodes $\cN_t$.

\noindent\textbf{Landmark graph.}
To anchor the scene graph and occupancy map information to navigation, we use a landmark graph $\cL_t = \{l_{t, i}\}$ to discrete the navigation area,
where $l_{t,i}$ is a 2D location extracted from a Voronoi node graph~\cite{kalra2009incremental}.
The Voronoi graph partitions the navigation area based on proximity to a set of key locations. Specifically, we define two types of key locations:
\emph{frontier locations} representing the spatial information and \emph{instance locations} representing the object information. The frontier locations are clustered from the occupancy map following the method in \cite{yu2023l3mvn}.
The instance locations are the projection of instance nodes $\cN_t$ in the occupancy map.
Using these frontier and instance locations, we construct a Voronoi graph with a Generalized Voronoi Diagram~\cite{wu2024voronav}.

\IncMargin{0.5em}
\SetAlgoSkip{}
\begin{algorithm}[t]

\caption{Pipeline of \newname}
\label{algo:fcog}
\SetKwInOut{AlgoInput}{Input}
\SetKwInOut{AlgoOutput}{Output}
\SetKwFunction{AgentObservation}{AgentObservation}
\SetKwFunction{CognitiveMapConstruction}{CognitiveMapConstruction}
\SetKwFunction{CognitiveMapPrompting}{CognitiveMapPrompting}
\SetKwFunction{CognitiveProcessModeling}{CognitiveProcessModeling}
\SetKwFunction{ObserveEnvironment}{ObserveEnvironment}
\SetKwFunction{LLM}{LLM}
\SetKwFunction{VLM}{VLM}
\SetKwFunction{SetOfBox}{SetOfBox}
\SetKwFunction{LaunchAsyncRecognition}{LaunchAsyncRecognition}
\SetKwFunction{AsyncRecognitionReady}{AsyncRecognitionReady}
\SetKwFunction{CollectRecognition}{CollectRecognition}
\SetKwFunction{SemanticUpdate}{BoxDet Recognition}
\SetKwFunction{RelationRecognition}{RelationRecognition}
\SetKwFunction{RelationUpdate}{RelationUpdate}
\SetKwFunction{LandmarkGraphUpdate}{LandmarkGraphUpdate}
\SetKwFunction{AchieveGoal}{AchieveGoal}
\SetCommentSty{\color{gray}\scriptsize} %
\SetKwComment{Comment}{}{}  %

\definecolor{lightblue}{RGB}{69, 110, 196}
\definecolor{lightgreen}{RGB}{33, 140, 33}
\definecolor{nowblue}{RGB}{28, 27, 255}
\definecolor{lightgray}{RGB}{155, 155, 155}

\newcommand{\RightComment}[1]{{\hfill{\color{lightgray}$\triangleright$~#1}}}
\newcommand{\LeftComment}[1]{{{\color{lightgray}$\triangleright$~#1}}}
\newcommand{\RevisionLeftComment}[1]{{\color{lightgray}\textnormal{$\triangleright$~#1}}}

\AlgoInput{Target category $c$}
\AlgoOutput{ Task completion status}

\Repeat{$a_t$ is \text{stop}}{
    $\cI_{t} \gets$ \textit{AgentObservation}($t$)\;

    \If{$t \bmod 2 = 0$}{

    $\cS^{\mathrm{box}}_t \gets$ \textit{BoxDet Detection}($\cI_t, \cS^{\mathrm{box}}_{t-1}$); \RightComment{Sec. 3.1}

    $\textbf{\textit{LaunchAsyncRecognition}}(\textit{SetOfBox}(\cI_t, \cS^{\mathrm{box}}_t))$; \RightComment{Sec. 3.1.1}

    $\cM_t\gets$ \textit{OccupancyMapConstruction}($\cI_t, \cS^{\mathrm{box}}_t$);

    }

    \If{\textbf{\textit{AsyncRecognitionReady}}()}{
        $\hat{y}_{\tau} \gets {\color{lightblue}VLM}CollectRecognition()$;

        $\cS^{\mathrm{box}}_t \gets \textit{SemanticFusion}(\cS^{\mathrm{box}}_t, \hat{y}_{\tau})$; \RightComment{Sec. 3.1.2}

        $r_t \gets {\color{lightblue}LLM}RelationRecognition(\cS^{\mathrm{box}}_t)$\;

        $\cS_t \gets \textit{RelationUpdate}(\cS_{t-1}, \cS^{\mathrm{box}}_t, r_t)$; \RightComment{Sec. 3.2.1}
    }

    \If{\textit{goal} is null \textbf{ or } \textit{Achieved}(\textit{goal})}{

    $\cL_t \gets \textit{LandmarkGraphUpdate}(\cM_t, \cS_t, \cL_{t-1})$;

    $\cP_t^{\mathrm{res}} \gets$ \textit{Cog.ResidualPrompting}($\{\cS_t, \cM_t, \cL_t\}$, $c$); \RightComment{Sec. 3.3}

    $state_t \gets {\color{lightblue}LLM}StateTransition(\cP_t^{\mathrm{res}})$;

    \LeftComment{Given $state_t$, conduct different nav. strategies.}

    \lIf{$state_t = \text{BS}$}{\textit{goal} $\gets \textit{Confidence-driven}\allowbreak\textit{LandmarkSelection}(\cP_t^{\mathrm{res}},state_t, \cL_{t,\text{frontier}})$}
    \lIf{$state_t = \text{CS}$}{\textit{goal} $\gets \textit{Confidence-driven}\allowbreak\textit{LandmarkSelection}(\cP_t^{\mathrm{res}},state_t, \cL_{t,\text{relevant}})$}
    \lIf{$state_t = \text{OT}$}{\textit{goal} $\gets {\color{lightblue}VLM}LandmarkSelection(\cP_t^{\mathrm{res}},state_t, \cL_{t,\text{target}})$}
    \lIf{$state_t = \text{CV}$}{\textit{goal} $\gets {\color{lightblue}VLM}LandmarkSelection(\cP_t^{\mathrm{res}}, state_t,\cL_{t,\text{verify}} )$}
    \lIf{$state_t = \text{TC}$}{\textit{goal} $\gets  \cL_{t,\text{target}} $}
    }
    $a_t \gets Fast Marching Method(\textit{goal})$
}
\end{algorithm}
\SetAlgoSkip{smallskip}

\subsection{\textbf{\renew{Residual Cognitive Planning}}}
\label{sec:cog_pro}

\renew{We encode the cognitive map using residual landmark-centred prompts. At each planning call, the agent constructs a snapshot of its current node, cognitive state, frontier and explored nodes, room labels, object evidence, and valid candidate landmarks. By comparing this snapshot with the previous one, it extracts added or removed frontiers, newly explored nodes, new or changed room labels, newly associated object evidence, and agent movement. The previous snapshot is then replaced by the current snapshot. At the beginning of each episode, the residual memory is reset, and the first snapshot is treated as newly observed information.

The prompt combines current task and state context, residual scene changes, and decision-relevant information:
\begin{align}
\cP_t^{\mathrm{res}} = \{&\mathrm{PromptTask}(c,state_t),\mathrm{PromptMap}(\Delta\cC_t,\cL_t),\notag\\
&\mathrm{PromptAgent}(p_t,\cL_t,\mathcal{H}_t)\}.
\end{align}
Here, $c$ denotes the target object category, $state_t$ the current cognitive state, and $t^-$ the time of the previous planning call. The residual $\Delta\cC_t=\cC_t\ominus\cC_{t^-}$ captures changes between snapshots. $\cL_t$ contains valid candidate landmarks and their descriptions, while $p_t=(x_t,y_t,\theta_t)$ denotes the agent pose. $\mathrm{PromptMap}$ links scene changes to candidates; $\mathrm{PromptAgent}$ encodes their spatial relations to the agent and the history $\mathcal{H}_t$ of up to eight recently selected landmarks in broad or contextual search. This history discourages repeated selection without excluding valid candidates. The LLM uses these residuals and navigation memory to select a current candidate without reprocessing the full scene graph.}

\noindent\textbf{Map-to-landmark prompts.}
For each landmark $l_{t,i} \in \cL_t $, we integrate the scene information including surrounding objects along with their relationships, the room type and the frontier property.
We select object nodes $\cN_{t,l_i} \subseteq \cN_{t}$ within a certain distance threshold from a landmark $l_{t,i}$ in the scene graph $\cS_t$ as the surrounding objects.
These nodes are prompted to incorporate their semantic information and spatial relationships to other nodes, thereby embedding the structural information of the scene graph to achieve a richer understanding of the surrounding environment. In addition, we also attach to the landmark room type information which is obtained from the VLM during scene graph construction (Sec.~\ref{sec:cog_map}). We then calculate the distance from the landmark to the nearest frontiers in the occupancy map and mark it as a frontier if the distance is less than 1 meter.

\noindent\textbf{Agent-to-landmark prompts.}
We prompt the spatial relationship between the landmark and the agent. For each landmark $l_{t,i}$, we compute the landmark path from the agent to the landmark. Specifically, we calculate the distance between the landmark and the agent using the landmark graph $\cL_t$ via Dijkstra’s Algorithm. We also record whether this landmark has previously been reached by the agent, which helps to avoid redundant exploration.

\begin{figure}[t]
\begin{center}
  \includegraphics[width=1 \linewidth]{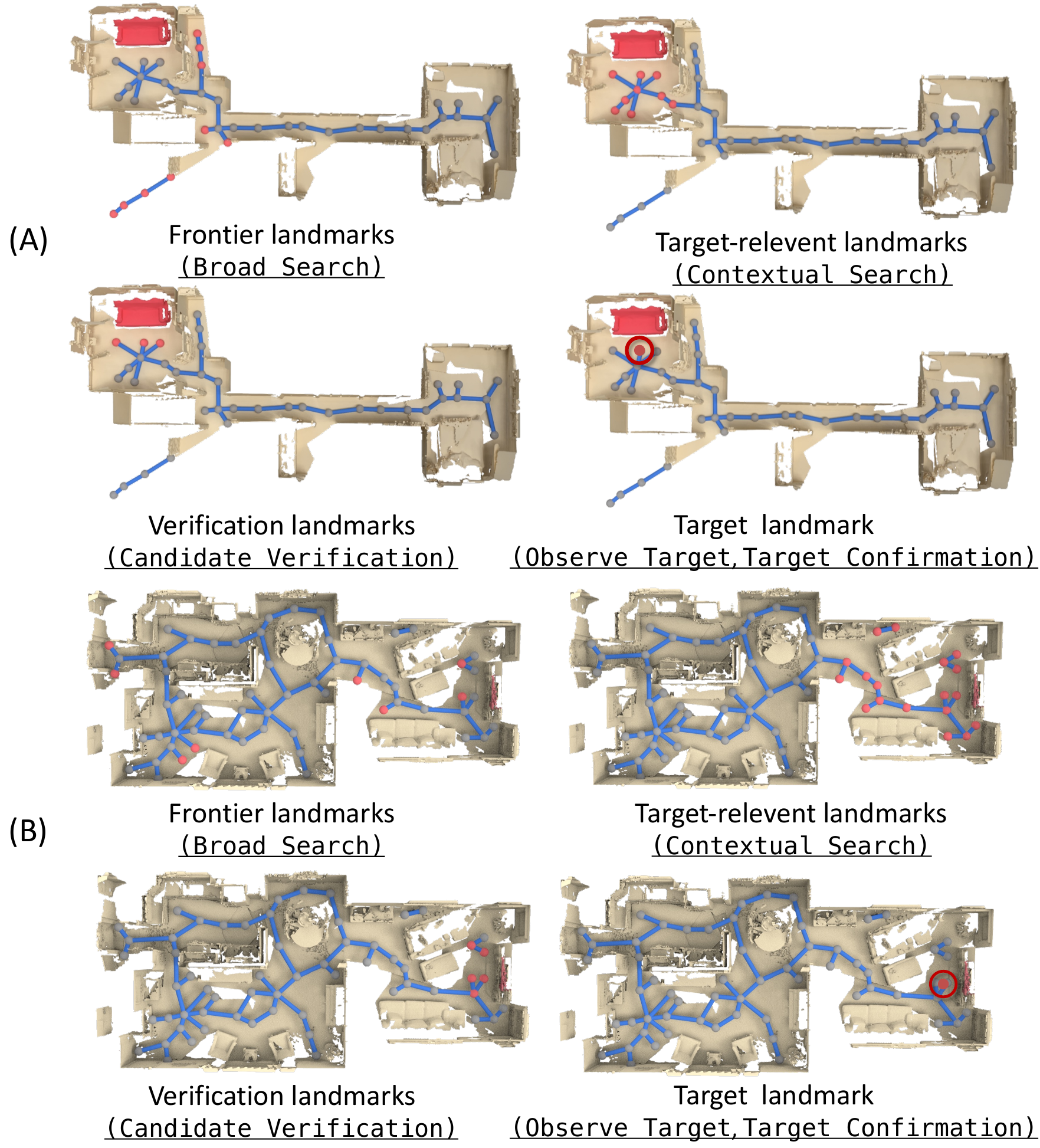}\vspace{-12pt}
\end{center}
   \caption{\textbf{State-related landmarks} (red dots) activated by different cognitive states. \emph{See the supplementary for a detailed explanation of landmarks.}}
\label{fig:landmarks}
\vspace{-18pt}
\end{figure}

\subsection{\textbf{Cognitive Process Modeling}}
\label{sec:cog_model}
\begin{table*}[t]
\centering
\resizebox{\textwidth}{!}{
\begin{tabular}{lcccccc}
\hline
\multirow{2}{*}{\textbf{Method}} & \multicolumn{2}{c}{\textbf{HM3D}} & \multicolumn{2}{c}{\textbf{MP3D}}  & \multicolumn{2}{c}{\textbf{RoboTHOR}} \\ \cmidrule(r){2-3} \cmidrule(r){4-5} \cmidrule(r){6-7}
 & SR $\left ( \% \right )\uparrow$ & SPL $\left ( \% \right )\uparrow$  & SR $\left ( \% \right )\uparrow$ & SPL $\left ( \% \right )\uparrow$ & SR $\left ( \% \right )\uparrow$ & SPL $\left ( \% \right )\uparrow$   \\
\hline
L3MVN~\cite{yu2023l3mvn} &54.2 &25.5 &34.9 &14.5 &41.2 &22.5 \\
VoroNav~\cite{wu2024voronav} &42 &26.0 &-- &-- &-- &-- \\
SG-NAV~\cite{yin2024sg} &54.0 &24.9 &40.2 &16.0 &47.5 &24.0 \\
OPENFMNAV~\cite{kuang2024openfmnav} &54.9 &22.4 &37.2 &15.7 &44.1 &23.3\\
TriHelper~\cite{zhang2024trihelper} &62.0 &25.3 &-- &-- &-- &--\\
CogNav &72.5 &26.2 &46.6 &16.1 &54.6 &24.3\\
\renew{ApexNav~\cite{zhang2025apexnav}} &\renew{59.6} &\renew{33.0} &\renew{39.2} &\renew{17.8} &\renew{--} &\renew{--}\\
\renew{ImagineNav++~\cite{wang2026imaginenav++}} &\renew{62.5} &\renew{32.8} &\renew{--} &\renew{--} &\renew{--} &\renew{--}\\
\renew{TrajRAG~\cite{wang2026trajrag}} &\renew{62.5} &\renew{33.9} &\renew{42.6} &\renew{18.0} &\renew{--} &\renew{--}\\
\renew{Stairway~\cite{gong2026stairway}} &\renew{65.4} &\renew{33.5} &\renew{44.5} &\renew{15.5} &\renew{--} &\renew{--}\\
\renew{EfficientNav~\cite{yang2026efficientnav}} &\renew{\textbf{80.0}} &\renew{\textbf{41.5}} &\renew{42.8} &\renew{19.6} &\renew{--} &\renew{--}\\
\hline
\renew{Fast-CogNav} &\renew{77.3} &\renew{38.9} &\renew{\textbf{49.2}} &\renew{\textbf{20.7}} &\renew{\textbf{60.4}} &\renew{\textbf{34.6}}\\
\hline
\end{tabular}
}
\vspace{2pt}
\caption{Comparison of SR and SPL on the HM3D ~\cite{ramakrishnan2021hm3d}, MP3D~\cite{Matterport3D} and RoboTHOR~\cite{deitke2020robothor} datasets.}
\vspace{-15pt}
\label{tab:benchmark}
\end{table*}

Inspired by the neuroscience evidence~\cite{crivelli2023goal} indicating that humans continuously update their cognitive states during object searches, we simulate this cognitive process by defining dense cognitive states, utilizing an LLM to determine the next cognitive state, and conducting the corresponding navigation strategy (See Algo.\ref{algo:fcog}).

\noindent\textbf{Cognitive states definition.}
To comprehensively encompass the cognitive states involved in object search, we define five cognitive states that progressively transition from exploration to identification:

\begin{itemize}
    \item \textbf{\textit{Broad Search}} (BS): Explore the environment without focusing on any specific object or room information related to the target object category $c$.

    \item \textbf{\textit{Contextual Search}} (CS): Investigate the rooms that are likely to contain the target or examine surrounding landmarks associated with objects closely related to the target.

    \item \textbf{\textit{Observe Target}} (OT): Recognize a potential target object based on the detection from the foundational model.

    \item \textbf{\textit{Candidate Verification}} (CV): Navigate to additional landmarks to verify the potential target object.

    \item \textbf{\textit{Target Confirmation}} (TC): Confirm the potential object as the target by analyzing the surrounding environment and navigation history, then approach it directly.

\end{itemize}

\renew{
\noindent\textbf{Cognitive state transitions.}
At each planning event, the LLM selects a cognitive state from the residual prompt defined in Sec.~\ref{sec:cog_pro}. This retains the state-transition formulation of \name\ while changing the representation of its decision context. Cognitive-state reasoning and landmark selection are treated as separate operations: the confidence mechanism described below reduces additional landmark-selection queries in broad and contextual search.}

\renew{\noindent\textbf{Confidence-driven landmark selection.}
For \textit{BS} and \textit{CS}, we
rank valid landmarks by a planning cost:
\begin{equation}
    c_t(l)
    =
    d_t(l)
    - \lambda_o \phi_o(g,l)
    - \lambda_r \phi_r(g,l)
    + \lambda_h \phi_h(l),
\end{equation}
where the four terms represent navigation distance,
target-related object relevance, room relevance, and a
penalty for recent selection, respectively, with $\lambda$
controlling their weights. Lower cost indicates a
more preferable landmark. We directly select the lowest-cost
candidate when its semantic evidence is sufficiently strong
and its cost advantage over the second-best candidate is
sufficiently large. Otherwise, the LLM selects a valid
landmark using the residual cognitive prompt. This avoids
additional landmark-selection queries for clear decisions
while retaining LLM reasoning for uncertain cases.}

\renew{Navigation strategies depend on the current cognitive
state. Using confidence-driven selection, \textit{Broad Search}
explores frontier landmarks in $\cL_{t,\text{frontier}}$,
while \textit{Contextual Search} examines target-related
landmarks in $\cL_{t,\text{relevant}}$. Upon detecting a
potential target, \textit{Observe Target} guides the agent
toward it. If the evidence remains inconsistent, the LLM
transitions to \textit{Candidate Verification} and selects
nearby landmarks from $\cL_{t,\text{verify}}$ to gather
additional observations. Once the target is confirmed,
\textit{Target Confirmation} directs the agent to a target
landmark in $\cL_{t,\text{target}}$.}

\renew{Online cognitive-map updates allow \newname\ to
revise incorrect decisions, including transitions from
\textit{Candidate Verification} back to \textit{Broad Search}.
The Fast Marching Method (FMM)~\cite{sethian1996fast}
generates local actions toward the selected landmark.
The agent outputs \texttt{STOP} upon reaching the target
landmark in \textit{Target Confirmation}.}
\section{Experiment}
\begin{figure*}[t]
\begin{center}
  \includegraphics[width=1\linewidth]{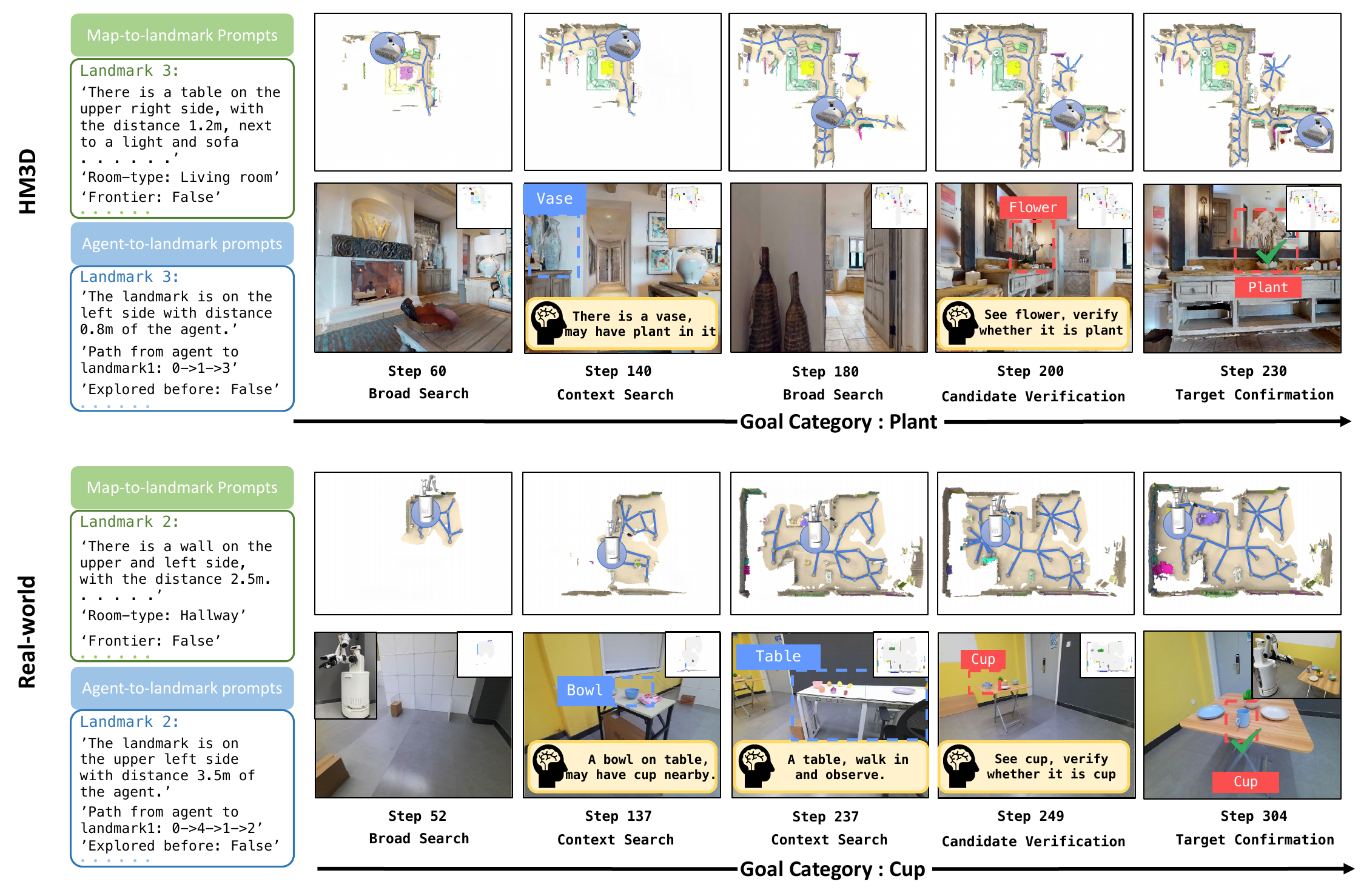}
\end{center}
\vspace{-15pt}
   \caption{\textbf{Navigation process visualization of \newname.} We provide visual results of navigation process for one synthetic scene and one real-world one. Cognitive maps encode scene information and facilitate landmark prompting, enabling the agent to explore environments efficiently and identify target objects accurately.}
\label{fig:gallery}
\vspace{-12pt}
\end{figure*}
We evaluate the performance of our proposed method through extensive benchmarks in two high-fidelity simulation environments: Habitat-Sim~\cite{szot2021habitat} and AI2-THOR~\cite{kolve2017ai2}. To further validate the efficacy of our individual design components, we conduct comprehensive ablation studies. Beyond simulation, we deploy our framework on a Unitree Go2 and a custom-built wheeled humanoid robot to demonstrate its robustness and generalizability in real-world scenarios.

\subsection{\textbf{Experiment Setup}}
\noindent\textbf{Datasets.} Our simulated experiments are conducted on three datasets:
1) The HM3D~\cite{ramakrishnan2021hm3d} dataset, a large-scale 3D indoor scene dataset for simulating embodied AI tasks. It includes 20 high-fidelity reconstructions of entire buildings and 2K validation episodes for object navigation tasks across six goal object categories;
2) The MP3D~\cite{Matterport3D} dataset, a comprehensive 3D indoor environment dataset created from real-world building scans. It contains 11 indoor scenes and 1.8K validation episodes for object navigation tasks across 21 goal object categories;
3) The RoboTHOR~\cite{deitke2020robothor} dataset, contains 1.8K validation episodes on 15 validation environments with 12 goal object categories.

\noindent\textbf{Evaluation Metrics.}
We use three metrics~\cite{anderson2018evaluation} to evaluate object navigation performance:
\begin{itemize}
    \item SR: the rate of successful robot navigation episodes overall, while the robot reaches within a certain distance of the target object is judged to be successful.
    \item SPL: the success rate normalized by the optimal path length, favoring agents that reach the target efficiently, with shorter paths being preferred over longer, suboptimal routes.
    \item DTG: The final distance between the agent and the target object at the end of the navigation episode.
\end{itemize}

\noindent\textbf{Implementation Details.} For each episode, we set the maximum navigation step to 500. The observation of the agent is $640 \times  480$ RGB-D images,, with depth values ranging from $0.5$m to $5$m. The camera of agent is $0.9$m above the ground, with each forward action advancing $0.25$m and each rotation covering $30^{\circ}$. The occupancy map is configured as $960 \times  960$ with a resolution of $0.05$m. For instance detection, we utilize Qwen3-VL-8B-Instruct~\cite{qwen3technicalreport} as our paralleled detection model. In the cognitive process, GPT-3~\cite{brown2020language} is used as the large language model (LLM), and GPT-4v~\cite{achiam2023gpt} serves as the vision-language model (VLM) for decision-making during navigation. All perception and navigation modules of \newname\  are executed on a workstation equipped with an NVIDIA GeForce RTX 4090 D GPU (24GB VRAM). This hardware configuration ensures sufficient computational throughput for the concurrent execution of our multi-view geometric fusion and the 8B-parameter VLM identification stream.

\subsection{\textbf{Quantitative Experiments}}
\noindent\textbf{Comparison with baselines.}
\minor{Table~\ref{tab:benchmark} compares \newname\ with existing zero-shot navigation methods on the HM3D, MP3D, and RoboTHOR validation sets. The design of \newname\ focuses on the balance between navigation accuracy and processing time. On HM3D, EfficientNav achieves the highest SR ($80.0\%$) and SPL ($41.5\%$) among the listed methods. The default configuration of \newname\ achieves $77.3\%$ SR and $38.9\%$ SPL, improving on \name\ by $4.8$ and $12.7$ percentage points, respectively, while reducing average processing time from $3.03$~s to $0.81$~s per navigation step. Under the respective evaluation setups, this full-step processing time ($0.81$~s) is lower than the time reported for planning alone in EfficientNav-34B~\cite{yang2026efficientnav} ($0.87$~s per step). Within \newname, using GPT-4V sequentially for both recognition and planning raises SR to $80.0\%$ and SPL to $40.8\%$, but increases processing time to $2.51$~s per step.}

\minor{On MP3D and RoboTHOR, \newname\ achieves the highest reported SR and SPL among the listed methods. Compared with \name, SR and SPL increase by $2.6$ and $4.6$ percentage points on MP3D and by $5.8$ and $10.3$ percentage points on RoboTHOR, respectively. These gains are measured for the \newname\ system, which combines BoxDet perception with residual cognitive planning, confidence-driven landmark selection, and geometry-grounded relation reasoning.}

\begin{table*}[ht]
\centering
\renew{\resizebox{\textwidth}{!}{
\begin{tabular}{lccccccc}
\hline
\multirow{2}{*}{\textbf{Perception Method}} &
\multicolumn{2}{c}{\textbf{CA1M}} &
\multicolumn{2}{c}{\textbf{ScanNet++}} &
\multicolumn{2}{c}{\textbf{HM3D}} &
\multirow{2}{*}{\textbf{Efficiency (FPS) $\uparrow$}}
\\
\cmidrule(lr){2-3}
\cmidrule(lr){4-5}
\cmidrule(lr){6-7}
&
\textbf{AP$_{15}$ (\%) $\uparrow$} &
\textbf{AP$_{25}$ (\%) $\uparrow$} &
\textbf{AP$_{15}$ (\%) $\uparrow$} &
\textbf{AP$_{25}$ (\%) $\uparrow$} &
\textbf{\textbf{SR (\%)} $\uparrow$ } &
\textbf{\textbf{SPL (\%)} $\uparrow$} &  \\
\hline
ConceptGraphs~\cite{gu2024conceptgraphs} & -- & -- & -- & -- & 66.62 & 24.63 & 1.25 \\
OpenSEED + dense voxel fusion (CogNav) & -- & -- & -- & -- &72.5 & 26.2 & 0.56 \\
SGCDet~\cite{zhang2025boosting}
& 7.4 & 6.16 & 5.73 & 3.64 & 52.3 & 20.6 & 9.94 \\
VGGT-Det~\cite{cao2026vggt}
& 1.53 & 0.96 & 4.11 & 2.34 & 49.3 & 17.2 & 11.01 \\
TUN3D~\cite{konushin2025tun3drealworldsceneunderstanding}
& 5.85 & 4.65 & 6.59 & 3.59 & 61.3 & 25.8 & 2.48 \\
IGGT~\cite{li2025iggt}
& 7.75 & 3.83 & 7.64 & 3.65 & 67.9 & 28.5 & 8.26 \\
Boxer~\cite{detone2026boxer}
& 28.13 & 24.5 & 18.25 & 13.19 & 71.6 & 30.4  & 13.97  \\
\hline
BoxFusion~\cite{lan2025boxfusion}
& \textbf{31.22} & \textbf{25.66} & \textbf{37.46} & \textbf{31.36} & 61.7 & 26.6  & \textbf{20.00} \\
BoxDet
& \textbf{31.22} & \textbf{25.66} & \textbf{37.46} & \textbf{31.36} &\textbf{77.3} & \textbf{38.9} & 12.00 \\
\hline
\end{tabular}}}
\caption{\renew{
Comparison of 3D perception methods: AP$_{15}$ and AP$_{25}$ on CA1M and ScanNet++, downstream ObjectNav performance on the HM3D dataset, and detection module inference speed (FPS).
}}
\label{tab:boxdet_comparison}
\vspace{-14pt}
\end{table*}
\begin{figure}[t]
\centering
  \includegraphics[width=0.9\linewidth]{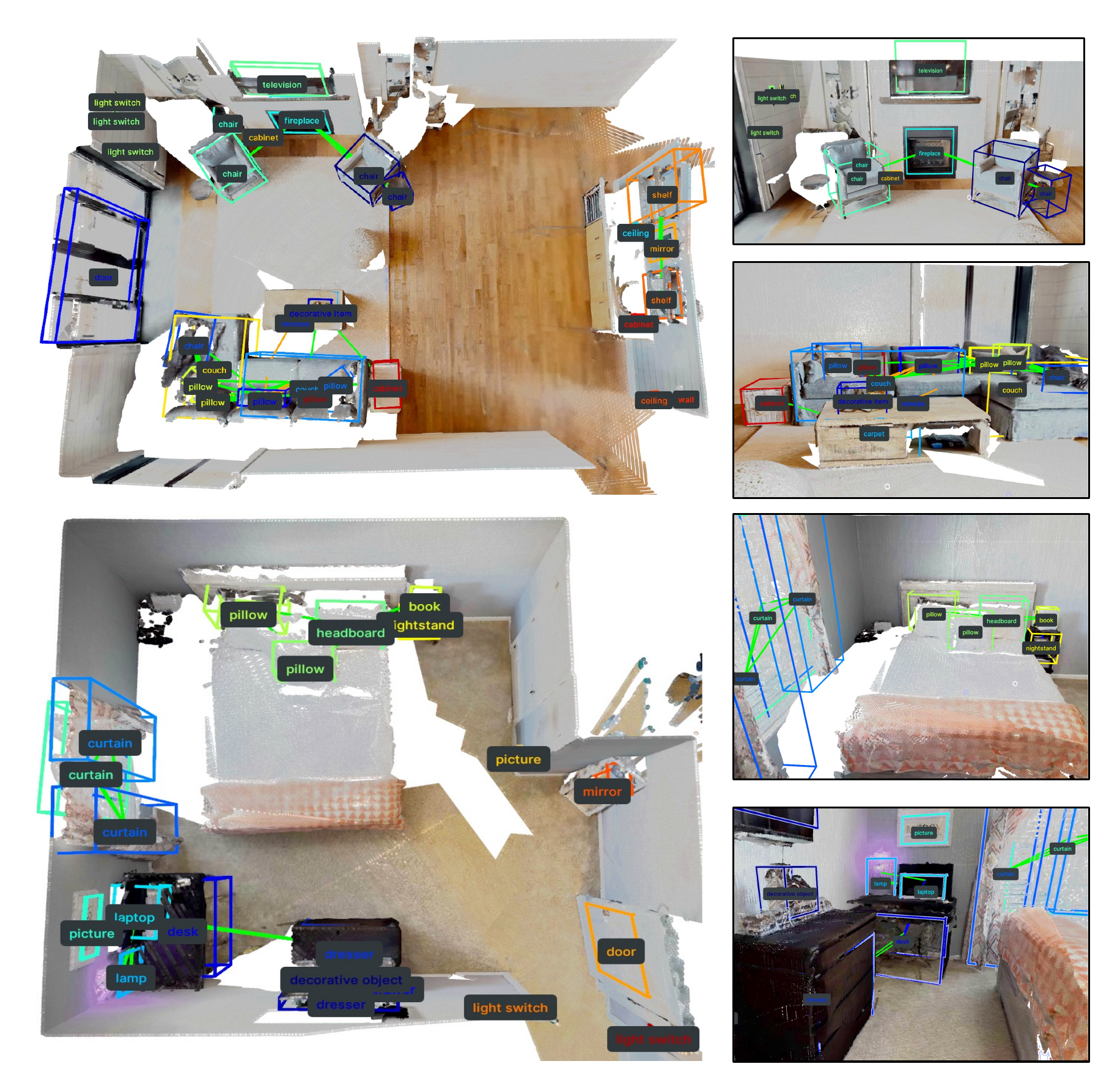}
\vspace{-8pt}
    \caption{\new{\textbf{Visualization of BoxDet.} Left panels show the 3D bounding box detection results within the navigation scene. Right panels provide corresponding zoomed-in views to highlight the localization precision of our method.}}
\label{fig:boxes}
\vspace{-6pt}
\end{figure}

\subsection{\textbf{Qualitative Experiments}}
\noindent\textbf{Navigation Process.}
Figure~\ref{fig:gallery} visualizes navigation in simulated and real-world environments, showing how \newname\ adaptively transitions among cognitive states to correct ambiguous predictions and locate the target. The successful real-robot example further demonstrates the practical applicability and sim-to-real generalizability of our framework.

\noindent\textbf{BoxDet visualization.}
\new{Figure~\ref{fig:boxes} visualizes the 3D object detection results of BoxDet in complex indoor environments. The results demonstrate accurate localization and recognition of both large furniture and small functional objects.}

\new{The zoomed-in views further show that the predicted boxes remain tightly aligned with object boundaries under clutter and challenging viewpoints. The successful detection of fine-grained open-vocabulary categories provides reliable spatial-semantic information for downstream navigation.}

\begin{table}[t]
\centering
\scalebox{1}{
\setlength{\tabcolsep}{0.7mm}{
\begin{tabular}{ccccccccc}
\hline
\multirow{2}{*}{\textbf{Method}} &\multirow{2}{*}{\textbf{BS}} & \multirow{2}{*}{\textbf{CS}} & \multirow{2}{*}{\textbf{OT}} & \multirow{2}{*}{\textbf{CV}} & \multirow{2}{*}{\textbf{TC}} & \multicolumn{3}{c}{\textbf{HM3D}}  \\ \cmidrule(r){7-9}
& & & & & &SR $\left ( \% \right ) \uparrow$ &SPL $\left ( \% \right ) \uparrow$  &DTG $\left ( m \right ) \downarrow$ \\
\hline
L3MVN~\cite{yu2023l3mvn} &$\checkmark$ &\ding{55} &$\checkmark$ &\ding{55} &\ding{55} &54.2 &25.5 &4.427\\
\cellcolor{gray!20} CogNav& \cellcolor{gray!20} $\checkmark$ &\cellcolor{gray!20} \ding{55} &\cellcolor{gray!20} $\checkmark$ &\cellcolor{gray!20} \ding{55} &\cellcolor{gray!20} \ding{55} &\cellcolor{gray!20} 55.2 &\cellcolor{gray!20} 24.6 &\cellcolor{gray!20} 3.320\\
\cellcolor{gray!20} CogNav&\cellcolor{gray!20} $\checkmark$ &\cellcolor{gray!20} $\checkmark$ &\cellcolor{gray!20} $\checkmark$ &\cellcolor{gray!20} \ding{55} &\cellcolor{gray!20} \ding{55} &\cellcolor{gray!20} 57.6&\cellcolor{gray!20} 24.9&\cellcolor{gray!20} 2.708 \\
SG-Nav~\cite{yin2024sg}&$\checkmark$ &\ding{55} &$\checkmark$ &$\checkmark$ &\ding{55}&54.0&24.9&--\\
\cellcolor{gray!20} CogNav&\cellcolor{gray!20} $\checkmark$ &\cellcolor{gray!20} $\checkmark$ &\cellcolor{gray!20} $\checkmark$ &\cellcolor{gray!20} $\checkmark$ &\cellcolor{gray!20} \ding{55}&\cellcolor{gray!20} 67.2&\cellcolor{gray!20} 25.3&\cellcolor{gray!20} 1.983\\
TriHelper~\cite{zhang2024trihelper} &$\checkmark$ &\ding{55} &$\checkmark$ &\ding{55} &$\checkmark$ &62.0&25.3&3.873\\
\cellcolor{gray!20} CogNav&\cellcolor{gray!20} $\checkmark$ &\cellcolor{gray!20} $\checkmark$ &\cellcolor{gray!20} $\checkmark$ &\cellcolor{gray!20} \ding{55} &\cellcolor{gray!20} $\checkmark$ &\cellcolor{gray!20} 68.8&\cellcolor{gray!20} \textbf{33.6}&\cellcolor{gray!20} 1.423\\
\hline
\cellcolor{gray!20} CogNav&\cellcolor{gray!20} $\checkmark$ &\cellcolor{gray!20} $\checkmark$ &\cellcolor{gray!20} $\checkmark$ &\cellcolor{gray!20} $\checkmark$ &\cellcolor{gray!20} $\checkmark$ &\cellcolor{gray!20}  \textbf{72.5} &\cellcolor{gray!20}  26.2 & \cellcolor{gray!20} \textbf{1.255}\\
\hline
\end{tabular}
}
}
\vspace{2pt}
\caption{Ablation study of different cognitive states. BS, CS, CV and TC represent Broad Search, Contextual Search, Candidate Verification and Target Confirmation in Cognitive Process Modeling, respectively, on the HM3D dataset~\cite{ramakrishnan2021hm3d}.}
\label{tab:state}
\vspace{-10pt}
\end{table}
\begin{table}[t]
\centering
\scalebox{1.1}{
\setlength{\tabcolsep}{1mm}{
\begin{tabular}{lccc}
\hline
\multirow{2}{*}{\textbf{Method}} & \multicolumn{3}{c}{\textbf{HM3D}}  \\ \cmidrule(r){2-4}
&SR $\left ( \% \right ) \uparrow$ &SPL $\left ( \% \right ) \uparrow$  &DTG $\left ( m \right ) \downarrow$ \\
\hline
Only object categories &63.3 &21.3 &2.651 \\
Remove edges &68.2 &21.8 &1.895\\
Remove room-type &71.6 &25.2 &1.466\\
\hline
Remove spatial information &64.5 &21.5 &1.752  \\
Remove navigation history &67.8 &22.3 &1.523\\
\hline
Complete Prompt & \textbf{72.5} & \textbf{26.2} & \textbf{1.255} \\
\hline
\end{tabular}
}
}
\caption{Ablation study of different prompting and planning strategies on the HM3D dataset~\cite{ramakrishnan2021hm3d} for \name.}
\label{tab:cogmap}
\vspace{-8pt}
\end{table}

\subsection{\textbf{Detection Model.}}
\noindent\textbf{Quantitative Evaluation and Navigation Performance. }

\renew{Table~\ref{tab:boxdet_comparison} evaluates 3D box localization using class-agnostic AP at IoU thresholds of $0.15$ and $0.25$ on CA1M and ScanNet++. We additionally evaluate the task-level utility of each perception method by integrating its outputs into the same \newname\ navigation pipeline on HM3D. This downstream evaluation measures the combined influence of localization, semantic predictions, and temporal consistency on navigation, rather than standalone semantic classification accuracy.}

\renew{BoxDet and BoxFusion~\cite{lan2025boxfusion} share the geometric box generation and multi-view fusion pipeline and therefore obtain identical localization results under this protocol. Replacing crop-based CLIP recognition with Set-of-Box VLM recognition increases downstream SR from $61.7\%$ to $77.3\%$ and SPL from $26.6\%$ to $38.9\%$. This comparison supports the usefulness of the complete recognition design for ObjectNav, although it does not isolate the effect of global context from the change in recognition model.}

\begin{figure}[t]
\begin{center}
  \includegraphics[width=\linewidth]{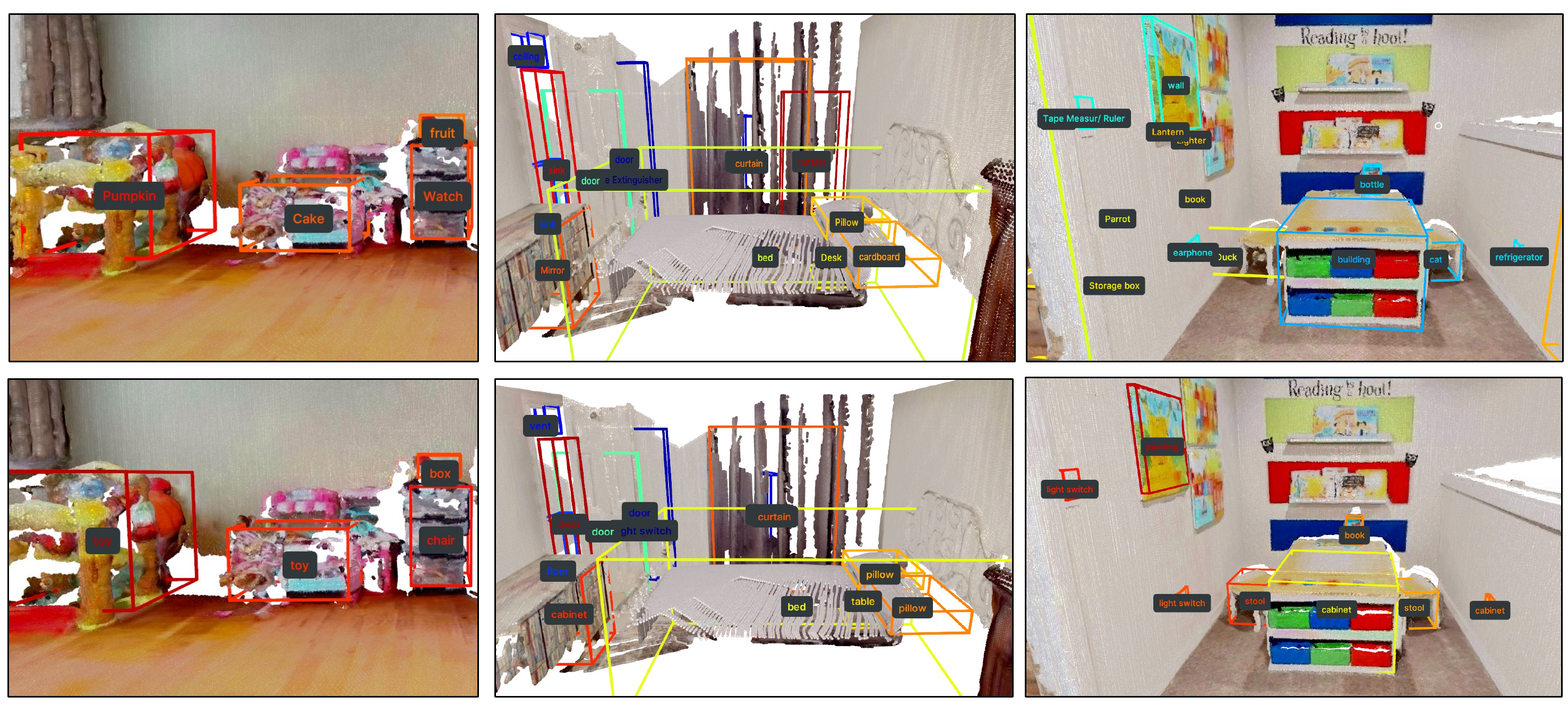}
\end{center}
\vspace{-6pt}
    \caption{\new{\textbf{Qualitative comparison of semantic labeling.} Compared with the semantic hallucinations produced by BoxFusion~\cite{lan2025boxfusion} (top), BoxDet (bottom) provides more accurate labels for common indoor objects.}}
\label{fig:boxes_comp}
\vspace{-20pt}
\end{figure}
\noindent\textbf{Qualitative Comparison of Semantic Labeling.}
\new{To further investigate the superiority of our approach, Figure~\ref{fig:boxes_comp} provides a visual comparison of the 3D detection labels generated by BoxFusion~\cite{lan2025boxfusion} (top) and our BoxDet (bottom). While both methods attempt open-vocabulary detection, BoxFusion frequently suffers from "hallucinations" or coarse semantic misalignments. As shown in the left and middle panels, BoxFusion incorrectly labels everyday objects as rare or irrelevant categories such as Pumpkin, Cake, and Watch.}

\renew{In contrast, BoxDet leverages parallelized VLM features to achieve much higher semantic fidelity. Our method accurately identifies common indoor items with fine-grained precision, correctly labeling them as toy, box, chair, and stool. Furthermore, the rightmost panel highlights BoxDet's ability to perceive small-scale functional objects like light switches, which are completely missed or mislabeled by BoxFusion. This enhanced semantic grounding ensures that our navigation agent receives accurate environmental feedback, which is a key factor behind the superior Success Rate (SR) observed in our quantitative experiments. }

\begin{table}[t]
\centering
\footnotesize
\setlength{\tabcolsep}{0.7mm}
\renewcommand{\arraystretch}{1}
\renew{\resizebox{\columnwidth}{!}{
\begin{tabular}{@{}lcccccccc@{}}
\hline
\textbf{Mehtod} & \textbf{Perception} & \textbf{RP} & \textbf{CS} & \textbf{RR} & \shortstack{\textbf{SG update}} & \shortstack{\textbf{SR (\%) $\uparrow$}} & \shortstack{\textbf{SPL (\%) $\uparrow$}} & \shortstack{\textbf{Time (s) $\downarrow$}} \\
\hline
CogNav & \shortstack{OpenSEED +voxel fusion} & --- & --- & --- & 1 & 72.5 & 26.2 & 3.03 \\
\hline
\multirow{4}{*}{\newname} & BoxDet & \ding{55} & \ding{55} & \ding{55} & 1 & 71.8 & 25.3 & 0.96 \\
& BoxDet & \ding{51} & \ding{55} & \ding{55} & 1 & 77.4 & 38.6 & 1.36 \\
& BoxDet & \ding{51} & \ding{51} & \ding{55} & 1 & 78.6 & 39.9 & 1.29 \\
& BoxDet & \ding{51} & \ding{51} & \ding{51} & 1 & 78.3 & 39.6 & 1.23 \\
\hline
\newname & BoxDet & \ding{51} & \ding{51} & \ding{51} & 2 & 77.3 & 38.9 & 0.81 \\
\newname & BoxDet & \ding{51} & \ding{51} & \ding{51} & 5 & 62.5 & 17.4 & 0.59 \\
\newname & BoxDet & \ding{51} & \ding{51} & \ding{51} & 10 & 43.3 & 9.6 & 0.41 \\
\hline
\end{tabular}}}
\caption{\renew{Component ablation on the HM3D dataset. RP: residual planning;
CS: confidence-driven selection; RR: geometry-grounded relation reasoning.
SG update: update interval; Time: seconds per navigation step.
Full Fast-CogNav enables all components with a two-step interval.}}
\label{tab:additional_components}
\vspace{-16pt}
\end{table}

\subsection{\textbf{Ablation Study}}
\noindent\textbf{Effects of States.}
Table~\ref{tab:state} evaluates the effects of cognitive states. Since unknown-environment exploration requires BS, we retain it and individually remove the other four states. Each state contributes to successful target discovery. Removing candidate verification (row 4) decreases SR by $3.7\%$ but increases SPL by $7.8\%$, because verification requires the agent to visit multiple viewpoints for observation and confirmation, increasing navigation path length. Comparisons with methods using subsets of the five states show that incorporating more states generally improves navigation performance. Among methods considering the same states, our approach also achieves better results, suggesting that cognitive-map prompting more effectively supports LLM understanding and reasoning by providing structured environmental information for navigation decisions.

\noindent\textbf{Analysis of Prompting.}
We also perform an ablation study to examine the effectiveness of different cognitive prompt components in our approach. Results are shown in Table~\ref{tab:cogmap}. Adding edges with room-type in map-to-landmarks prompts (rows 1-3) significantly improves performance by incorporating relationships with surrounding objects and the room in which the agent is located. Additionally, rows 4-5 confirm the effectiveness of prompting spatial information and navigation history for LLM inference, respectively.

\begin{table}[t]
\centering
\footnotesize
\setlength{\tabcolsep}{0.7mm}
\renewcommand{\arraystretch}{1}
\renew{\resizebox{\columnwidth}{!}{
\begin{tabular}{@{}lcccccc@{}}
\toprule
\multirow{2}{*}{\textbf{Module}}
& \multicolumn{2}{c}{\textbf{CogNav}}
& \multicolumn{2}{c}{\shortstack{\textbf{Fast-CogNav (GPT-4V)}}}
& \multicolumn{2}{c}{\textbf{Fast-CogNav}} \\
\cmidrule(lr){2-3}
\cmidrule(lr){4-5}
\cmidrule(lr){6-7}
& Time (s) & Calls
& Time (s) & Calls
& Time (s) & Calls \\
\midrule
Scene-graph updating
& 1.80 & 230 & 2.03 & 79 & 0.68 & 81 \\
Landmark-graph updating
& 0.85 & 26  & 0.85 & 13 & 0.85 & 14 \\
Room-type recognition
& 1.80 & 23  & 1.80 & 13 & 0.80 & 14 \\
Cognitive-map prompting
& 0.60 & 15  & 0.70 & 11 & 0.70 & 11 \\
Cognitive-process modeling
& 3.40 & 15  & 3.90 & 11  & 3.90 & 11 \\
\midrule
\textbf{Overall time/step (s)}
& \multicolumn{2}{c}{3.03}
& \multicolumn{2}{c}{2.51}
& \multicolumn{2}{c}{\textbf{0.81}} \\
\bottomrule
\end{tabular}}}

\caption{\renew{Timing comparison on the HM3D dataset: Time is seconds per call, Calls is calls per episode, and the last row gives seconds per navigation step.
Both Fast-CogNav variants use GPT-4V planning, with sequential GPT-4V recognition or asynchronous local Qwen3-VL-8B recognition.}}
\vspace{-2pt}
\label{tab:re_time_analysis}
\end{table}

\renew{\noindent\textbf{Additional component analysis.}
Table~\ref{tab:additional_components} shows that BoxDet reduces latency from $3.03$ to $0.96$~s per step, with minor accuracy losses. Residual planning improves SR to $77.4\%$ and SPL to $38.6\%$, although latency increases to $1.36$~s. Its primary benefit is therefore more effective navigation rather than lower per-step computation. Confidence-driven selection avoids additional LLM queries for clear decisions, further improving SR to $78.6\%$ and SPL to $39.9\%$ while reducing latency to $1.29$~s. Geometry-grounded reasoning reuses object semantics and 3D geometry to avoid repeated visual inference, lowering latency to $1.23$~s, with SR of $78.3\%$ and SPL of $39.6\%$. Two-step graph updates yield the final $77.3\%$ SR and $38.9\%$ SPL at $0.81$~s per step.}

\renew{\noindent\textbf{Update frequency and runtime.}
Two-step updates reduce latency by $34.1\%$ relative to per-step updates, with losses of $1.0$ percentage point in SR and $0.7$ percentage points in SPL. Longer intervals further reduce latency but substantially degrade accuracy (Table~\ref{tab:additional_components}), motivating our two-step choice. Table~\ref{tab:re_time_analysis} shows that even sequential GPT-4V execution lowers latency from $3.03$ to $2.51$~s, indicating gains beyond lightweight model selection. The final configuration reduces scene-graph update time from $1.80$ to $0.68$~s per call and calls from $230$ to $81$ per episode. Cognitive-modeling calls decrease from $15$ to $11$, despite an increase in per-call time from $3.40$ to $3.90$~s. These results demonstrate complementary gains from recognition, reduced invocation frequency, and asynchronous execution rather than uniformly faster individual calls.}

\begin{table}[!t]
    \centering
    \small
    \begin{tabular*}{\columnwidth}{@{\extracolsep{\fill}}lcc@{}}
        \hline
        & \multicolumn{2}{c}{Time per meter (s/m) $\downarrow$} \\
        \cline{2-3}
        Environment or platform & Reference & \newname \\
        \hline
        HM3D ObjectNav & $2.53$ & $3.89$ \\
        MP3D              & $2.68$ & $4.16$ \\
        \hline
        Unitree Go2       & $1.74$ & $3.72$ \\
        Wheeled humanoid  & $3.08$ & $5.25$ \\
        \hline
    \end{tabular*}
\caption{\minor{Average navigation time per meter in simulation and on physical robots. The reference follows a ground-truth shortest path in simulation and a known path on each robot.}}
    \label{tab:navigation_time_per_meter}
\vspace{-12pt}
\end{table}

\minor{\noindent\textbf{Navigation time per meter.} Table~\ref{tab:re_time_analysis} reports processing time per navigation step. To quantify the time required to travel one meter, Table~\ref{tab:navigation_time_per_meter} compares \newname\ with reference-path navigation in simulation and on both physical robots. On the robots, the measurements include physical motion, sensing, control, and communication with the offboard planner.}

\section{Conclusion and Future Work}
\renew{In this paper, we have proposed \newname, an efficiency-oriented extension of \name\ for zero-shot object goal navigation. While retaining the five-state cognitive formulation, \newname\ improves the perception and planning pipeline through BoxDet, residual cognitive planning, confidence-driven landmark selection, geometry-grounded relation reasoning, and asynchronous, reduced-frequency processing. Experiments demonstrate competitive navigation performance and a reduction in average processing time from $3.03$~s to $0.81$~s per step relative to \name\ under our evaluation setup. Deployment on two physical robots further demonstrates the practical applicability of the framework.
}

\renew{
\noindent\textbf{Limitations and Future Work.}
\newname\ depends on object recognition and LLM reasoning, with incorrect semantic evidence potentially causing inefficient exploration. Reduced-frequency updates and asynchronous recognition delay new scene information, while cognitive planning relies on an external GPT-4V service. Despite faster recognition, the cognitive map does not track object trajectories or temporal persistence. Future work will explore adaptive update scheduling, more capable local planners, and dynamic spatio-temporal memory for non-stationary environments.
}

\bibliographystyle{IEEEtran}
\bibliography{reference}

\makeatletter
\def\@IEEEBIOskipN{2pt}
\makeatother

\begin{IEEEbiography}[{\includegraphics[width=1in,height=1.25in,clip,keepaspectratio]{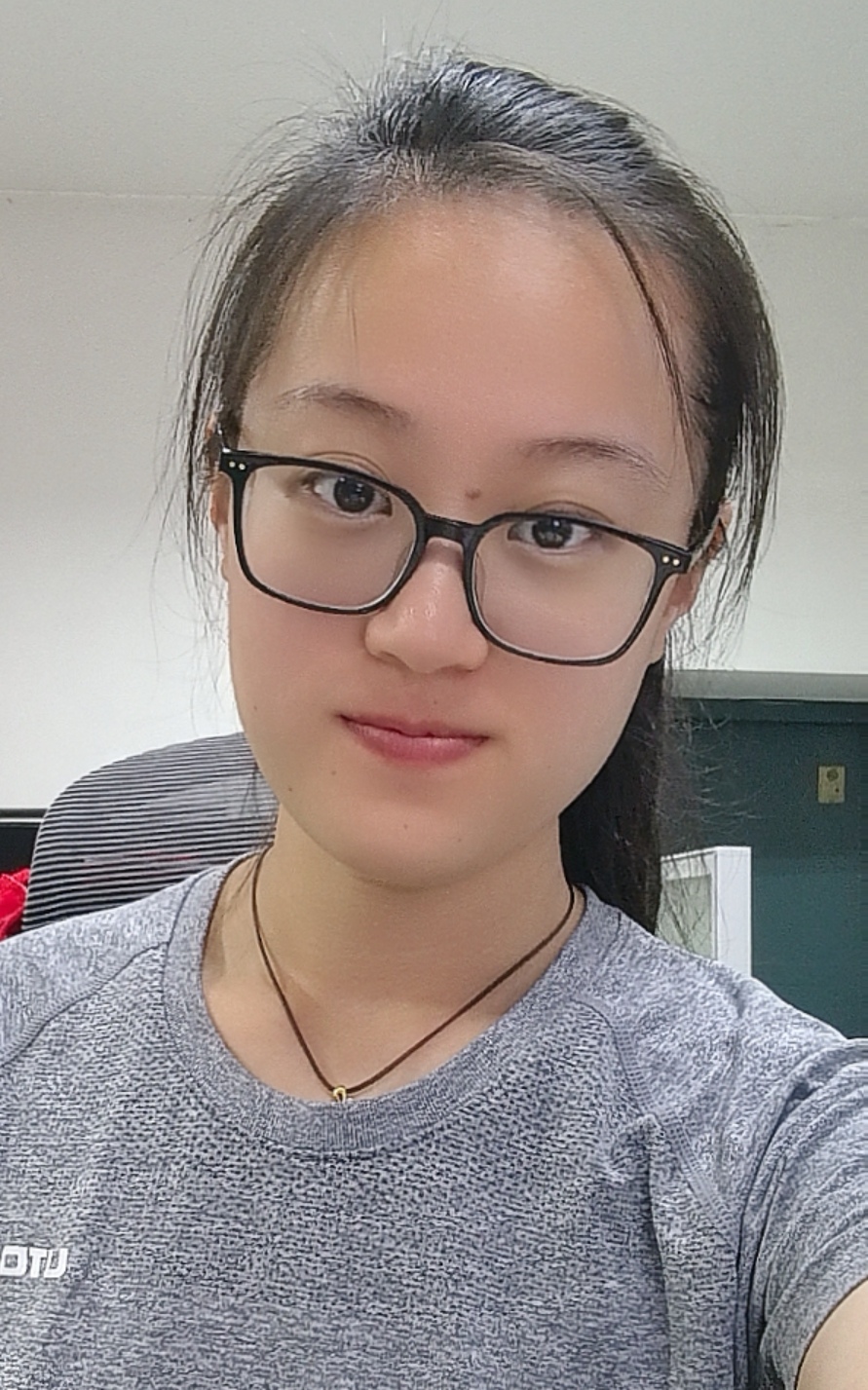}}]{Yihan Cao}
received the B.S. degree in computer science and technology from Jilin University (JLU), Changchun, China, in 2020. She is now a Ph.D. student at computer science from National University of Defense Technology, Changsha, China. Her research interests cover embodied intelligence and 3D vision.
\end{IEEEbiography}
\begin{IEEEbiography}[{\includegraphics[width=1in,height=1.25in,clip,keepaspectratio]{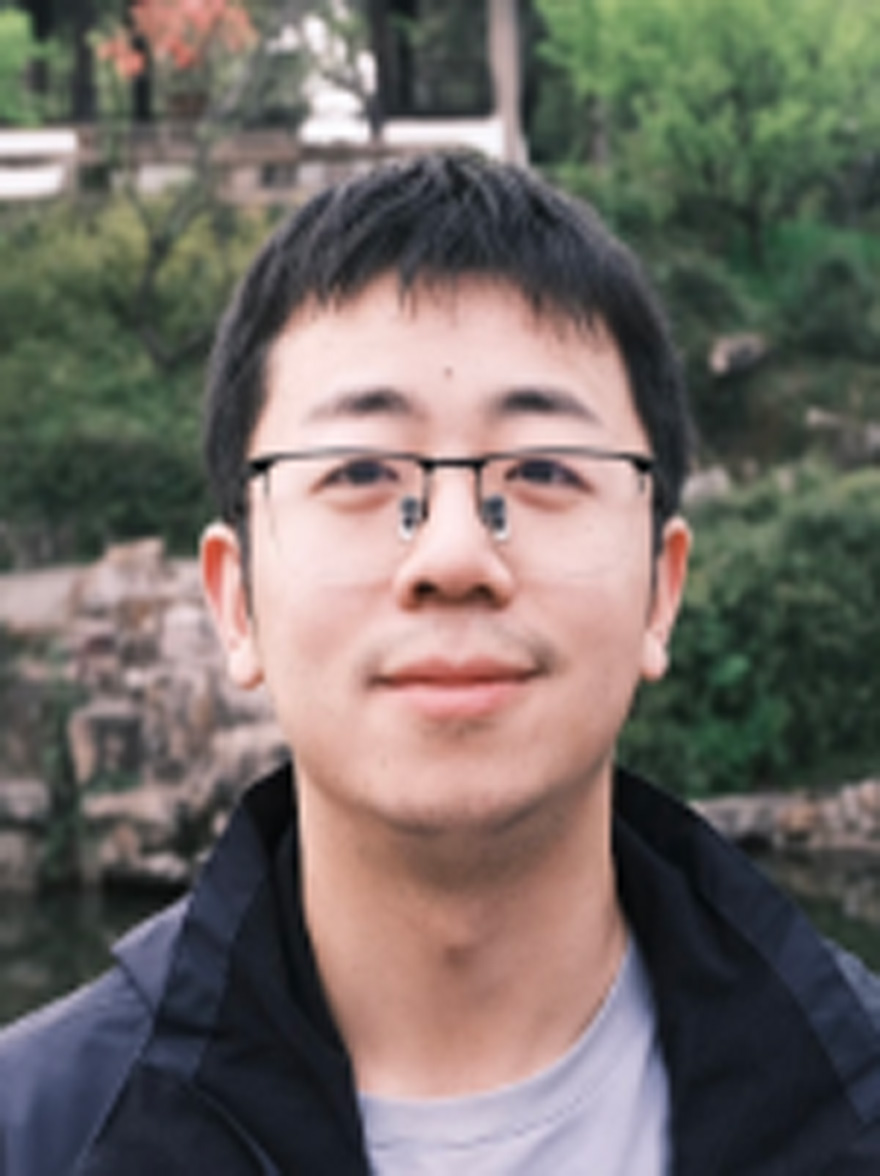}}]{Jiazhao Zhang}
 received the B.Eng. degree in software engineering from Shandong University, Jinan, China, in 2019, and the M.S. degree in computer science from National University of Defense Technology, Changsha, China in 2021. He is now a Ph.D. student at Peking University, Beijing, China. His research interests cover embodied intelligence.
\end{IEEEbiography}
\begin{IEEEbiography}[{\includegraphics[width=1in,height=1.25in,clip,keepaspectratio]{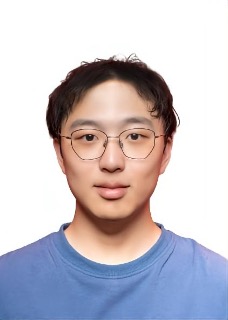}}]{Zhinan Yu}
received his B.E. degree in computer science and technology from Northwest Agriculture and Forest University (NWAFU) in 2022. He is now pursuing the Ph.D. degree at the National University of Defense Technology (NUDT). His research interests focus on 3D vision and robotic perception.
\end{IEEEbiography}

\begin{IEEEbiography}[{\includegraphics[width=1in,height=1.25in,clip,keepaspectratio]{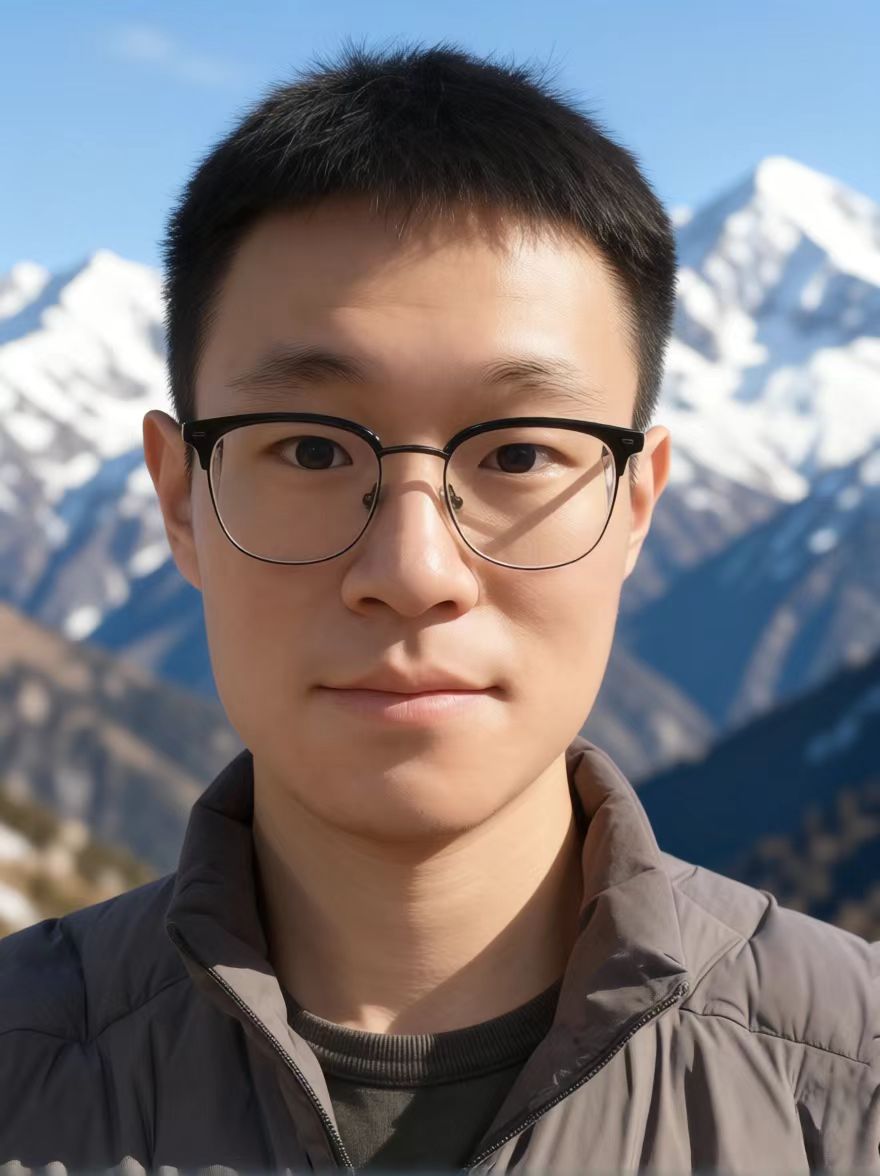}}]{Wengang Fan}
received his B.Eng. degree in communication engineering from National University of Defense Technology, China, in 2023. He is now a Ph.D. student at the School of Computer, National University of Defense Technology, China. His research interests cover 3D vision and embodied intelligence.
\end{IEEEbiography}

\begin{IEEEbiography}[{\includegraphics[width=1in,height=1.25in,clip,keepaspectratio]{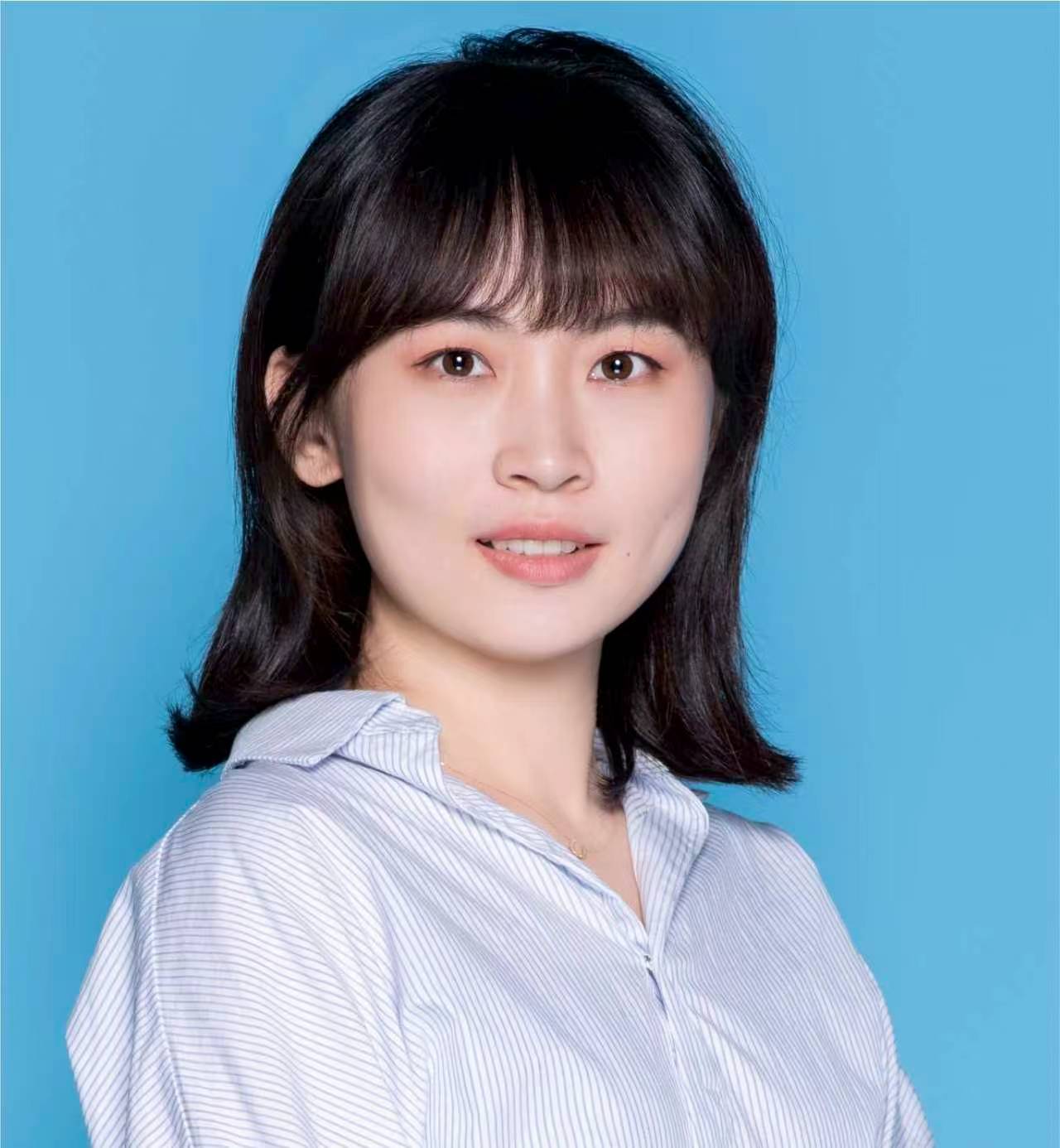}}]{Renjiao Yi}
 is an Associate Professor at the School
of Computer, National University of Defense Technology. She received her Ph.D. degree from Simon
Fraser University in 2019. She is interested in inverse rendering, 3D scene understanding \& editing,
and related AR applications.
\end{IEEEbiography}

\begin{IEEEbiography}[{\includegraphics[width=1in,height=1.25in,clip,keepaspectratio]{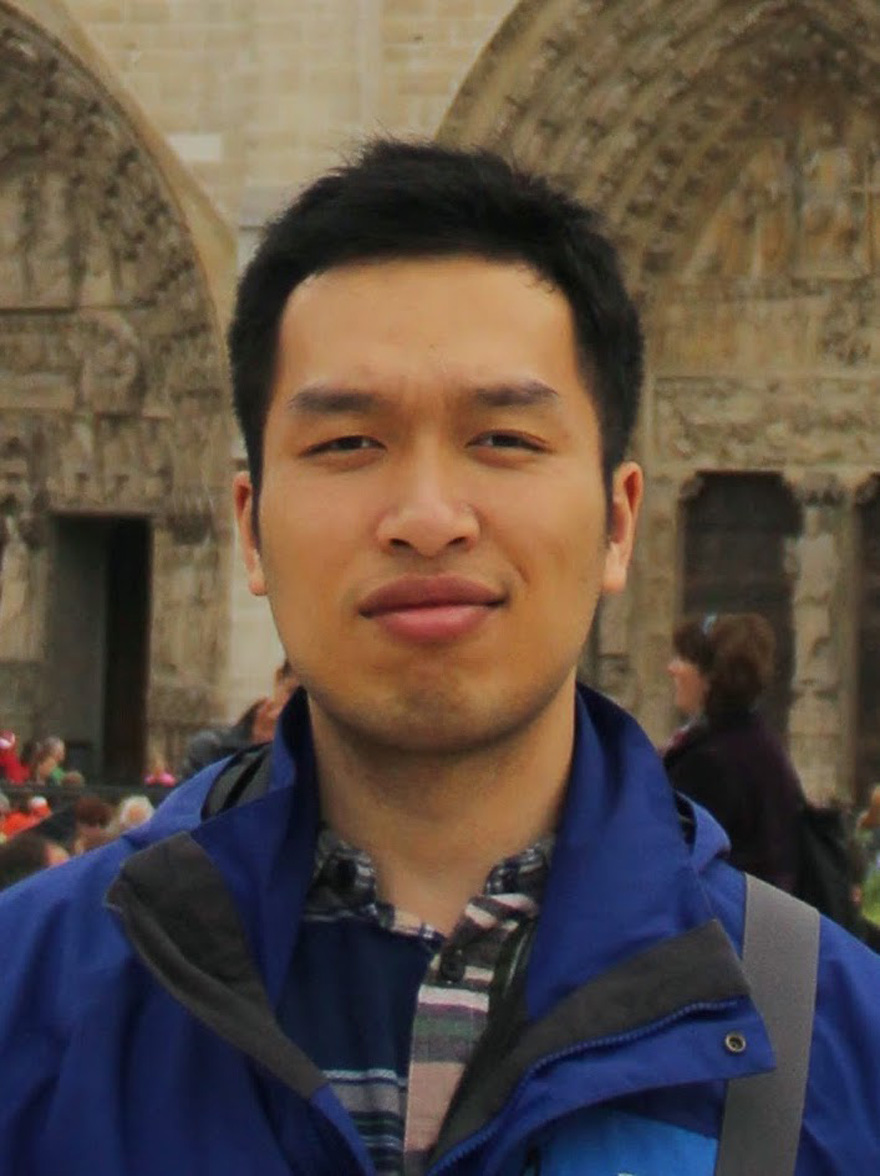}}]{Chenyang Zhu}
is a Professor at the School of Computer Science, National University of Defense Technology (NUDT). He holds both a Bachelor's and a Master's degree in Computer Science from NUDT, earned in June 2011 and December 2013, and completed his PhD at Simon Fraser University. His research focuses on computer graphics, 3D vision, robotic perception, and navigation.
\end{IEEEbiography}

\begin{IEEEbiography}[{\includegraphics[width=1in,height=1.25in,clip,keepaspectratio]{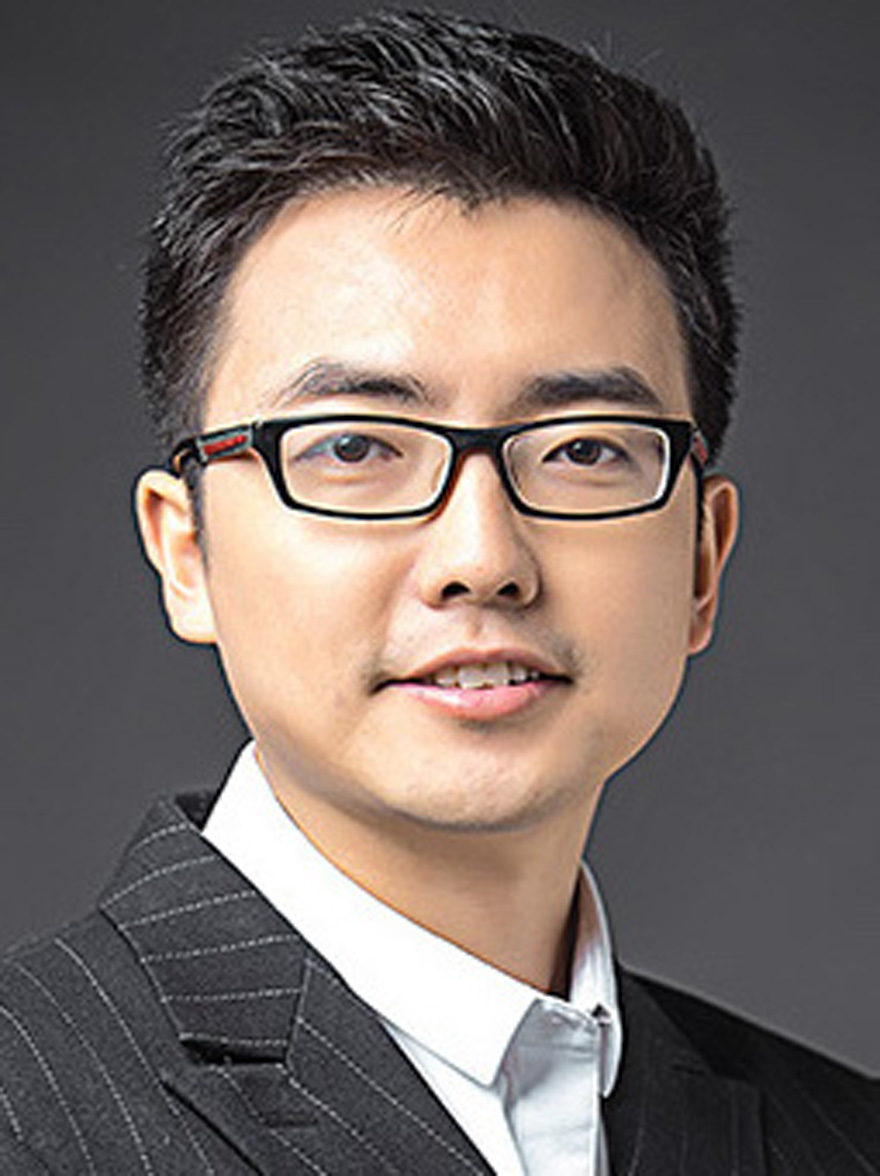}}]{Kai Xu}
received the Ph.D. degree in Computer Science from National University of Defense Technology (NUDT), Changsha, China, in 2011. He is an Adjunct Professor with Simon Fraser University, Burnaby, BC, Canada. During 2017-2018, he was a Visiting Research Scientist with Princeton University, Princeton, NJ, USA. He is currently a Professor at the Institute of AI for Industries, Chinese Academy of Sciences. His current research interests include 3D vision and embodied intelligence.
\end{IEEEbiography}

\end{document}